\pdfoutput=1
\documentclass[letterpaper]{article}
\usepackage[preprint]{aaai2027}      
\usepackage[hyphens]{url}
\usepackage{graphicx}
\usepackage{natbib}
\usepackage{caption}
\usepackage{algorithm}
\usepackage{algorithmic}

\usepackage{newfloat}
\usepackage{listings}
\DeclareCaptionStyle{ruled}{labelfont=normalfont,labelsep=colon,strut=off}
\floatstyle{ruled}
\newfloat{listing}{tb}{lst}{}
\floatname{listing}{Listing}

\usepackage{booktabs}
\usepackage{tabularx}
\usepackage{multirow}

\usepackage{amsmath, amssymb, amsthm}

\graphicspath{{figures/}}

\title{Compression, Selection, and Gating: Towards Efficient Medical Image De-annotation}

\author{
    Tao~Huang\textsuperscript{\rm 1},
    Zhiwei~Wang\textsuperscript{\rm 1},
    Wentao~Jiang\textsuperscript{\rm 1},
    Zihan~Wang\textsuperscript{\rm 1},
    Haimei~Zhao\textsuperscript{\rm 2},
    Sihan~Ma\textsuperscript{\rm 3},
    Zengmao~Wang\textsuperscript{\rm 1},
    Jing~Zhang\textsuperscript{\rm 1}\thanks{Corresponding author: jingzhang.cv@gmail.com}
}
\affiliations{
    \textsuperscript{\rm 1}School of Computer Science, Wuhan University, Wuhan, China\\
    \textsuperscript{\rm 2}School of Biomedical Engineering, The University of Sydney, Sydney, Australia\\
    \textsuperscript{\rm 3}College of Computing and Data Science, Nanyang Technological University, Singapore
}

\begin{document}

\maketitle

\begin{abstract}
    Clinical annotations in medical images obscure anatomy and induce spurious
    correlations; their removal requires anatomically coherent restoration.
    Existing two-stage pixel-space reconstruction methods rely
    on predicted masks to define restoration regions, causing localization errors to propagate directly
    to the recovered content.
    Diffusion-based latent-space restoration is a promising alternative,
    offering high fidelity at reduced computational cost.
    Representation Autoencoders (RAE) push this further by reconstructing
    images from the features of a pretrained visual encoder. However, generic
    visual encoders may not adequately capture medical image features, while the
    resulting high-dimensional tokens make diffusion expensive. In this paper, we propose \textbf{CSG} (Compression,
    Selection, and Gating), a redundancy-aware latent diffusion framework
    for annotation removal in multimodal medical images.
    \textbf{Compression} removes redundant latent channels,
    \textbf{Selection} identifies the regions that matter, and
    \textbf{Gating} allocates restoration capacity across channels.
    Guided by this principle, CSG concentrates diffusion computation
    on annotation-affected regions while preserving anatomical context,
    requiring no mask input at inference. Across real
    clinical ultrasound data and CT, MRI, and X-ray data with synthetic annotations,
    CSG achieves strong reconstruction and annotation-region restoration.
    Relative to the full-grid Plain variant, CSG cuts per-step Decoupled
    Diffusion Transformer (DDT) computation by 98\% and full-trajectory FLOPs
    by 87\%. Code and models are available at
    \url{https://github.com/MiliLab/CSG}.
\end{abstract}

\section{Introduction}

\begin{figure}[t]
    \centering
    \includegraphics[width=\columnwidth]{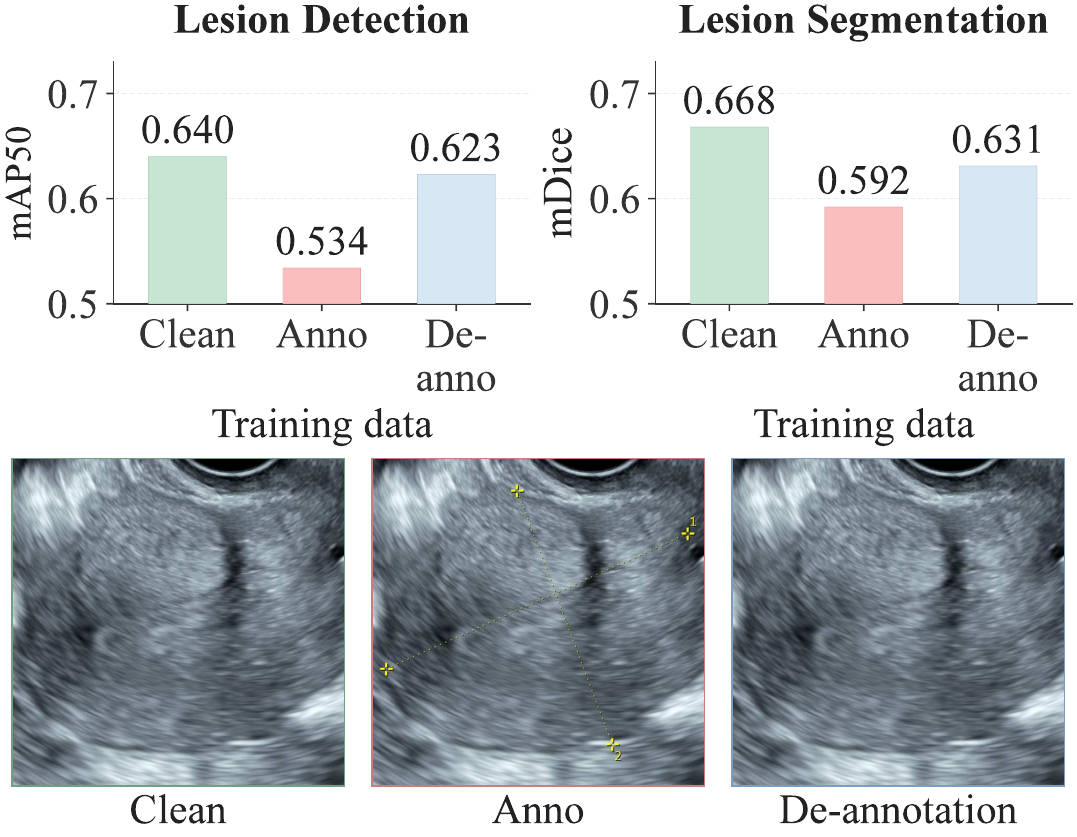}
    \caption{Effect of clinical annotation on downstream lesion analysis. Models are
        trained on Clean, Annotation, or CSG-de-annotated kidney ultrasound
        images and evaluated on the same clean data. Annotation degrades
        detection (LW-DETR, mAP$_{50}$) and segmentation (EoMT with DINOv3-S, mDice);
        de-annotation partially closes the gap, while clean training remains the
        upper bound. Bottom row: the corresponding ultrasound crop before
        annotation, with clinical calipers and measurement annotations, and after
        de-annotation.}
    \label{fig:mark_motivation}
\end{figure}

Clinical annotations, including labels, calipers, arrows, and contours, are
pervasive in medical images and provide shortcuts for downstream tasks. As
shown in Fig.~\ref{fig:mark_motivation}, models trained on annotation images
and evaluated on clean data suffer substantial degradation in downstream
lesion detection and segmentation~\cite{yao2020thyroid,chen2023ovarian};
de-annotation narrows this gap, though training on clean images remains the
upper bound. These annotations obscure anatomy, induce spurious training
correlations, and vary across institutions, reflecting the broader
phenomenon of shortcut learning in medical image
segmentation~\cite{lin2024shortcut}. De-annotation is therefore not ordinary
image erasure: a model must restore credible local structure in affected
regions while strictly preserving the original content
elsewhere~\cite{chen2023ovarian}, and since the ground-truth annotation mask
is usually unavailable at deployment, annotation removal must be performed
as a localized, structure-preserving conditional restoration problem without
mask input at inference.

Existing medical image annotation removal methods can be broadly divided
into pixel-space and latent-space approaches. Pixel-space methods directly
reconstruct corrupted regions through a two-stage localization-then-restoration
framework, where localization errors propagate to subsequent
restoration~\cite{liu2020erasenet,zhang2019ensnet,chen2023ovarian}.
Latent-space methods instead perform diffusion or reconstruction in a
compressed representation~\cite{rombach2022sd}; Representation Autoencoder
(RAE)~\cite{zheng2025rae,singh2026raev2} replaces the VAE latent with
pretrained visual features for richer detail, but such encoders may not
capture medical-specific structures, and the resulting latent space is
often redundant. Moreover, annotation removal is spatially localized and
channel-heterogeneous, yet existing methods lack such fine-grained adaptive
modeling. The key challenge is therefore to jointly achieve reliable
localization, high-fidelity restoration, controllable local modeling, and
low computational cost.

To address these issues, we propose CSG (Compression, Selection, and Gating),
a redundancy-aware latent diffusion framework for multimodal medical image
annotation removal. CSG is built on the observation that restoration
capacity should be allocated where it is needed: compact where the latent
space is redundant, sparse where the image is unaffected, and adaptive
where annotation strength varies across channels.

Guided by this principle,
CSG allocates restoration capacity hierarchically. \textbf{Compression} uses a
frozen domain-adapted MAE encoder~\cite{he2022masked} and a learnable channel
projection to remove redundant latent channels, constructing a compact DDT
latent space~\cite{wang2025ddt}; an auxiliary reconstruction constraint ties
this compact representation back to the original encoder features.
\textbf{Selection} trains a lightweight segmentation head to predict
annotation-related regions from encoder features, converting the
prediction into target tokens that cover the annotated area and context
tokens that cover their neighborhood, and routes only this token set to
sparse DDT computation. \textbf{Gating} further refines this selection and
modulates the injected noise strength of each latent channel per token,
using segmentation-conditioned features to adapt the noise strength to how
much each token and channel is affected by annotation. Unlike mask-concatenation methods, CSG coordinates spatial selection and
channel-wise noise strength from shared annotation evidence, focusing
restoration on annotated regions while preserving clean background without
test-time masks.

Across real clinical ultrasound and synthetic-annotated CT, MRI, and X-ray
benchmarks, CSG achieves the best ROI restoration (30.62\,dB
PSNR$_{\mathrm{ROI}}$, +2.16\,dB over the strongest baseline on ultrasound),
cuts per-step DDT FLOPs by 98\% (2.9$\times$ throughput vs.\ Plain), and
recovers 84\%/51\% of the downstream detection/segmentation gaps.
We summarize our contributions as follows:

\begin{enumerate}
    \item \textbf{PCA-inspired learnable latent-channel compression.}
          We introduce a fixed-dimensional learnable projection on top of a frozen
          medical-domain representation. The projection removes channel redundancy
          and enables RAE diffusion restoration in a compact latent space.
    \item \textbf{Annotation-aware latent token selection and sparse
              denoising.} We convert predicted annotation regions into target and context
          token sets, allocating denoising computation along the spatial dimension
          without feeding a ground-truth mask at inference.
    \item \textbf{Channel-adaptive noise injection.} Based on token features and
          region conditions, we adaptively control the injected noise strength of
          different latent channels in retained tokens, providing finer-grained local
          restoration control than uniform spatial modulation.
\end{enumerate}


\begin{figure*}[!t]
    \centering
    \includegraphics[width=0.98\textwidth]{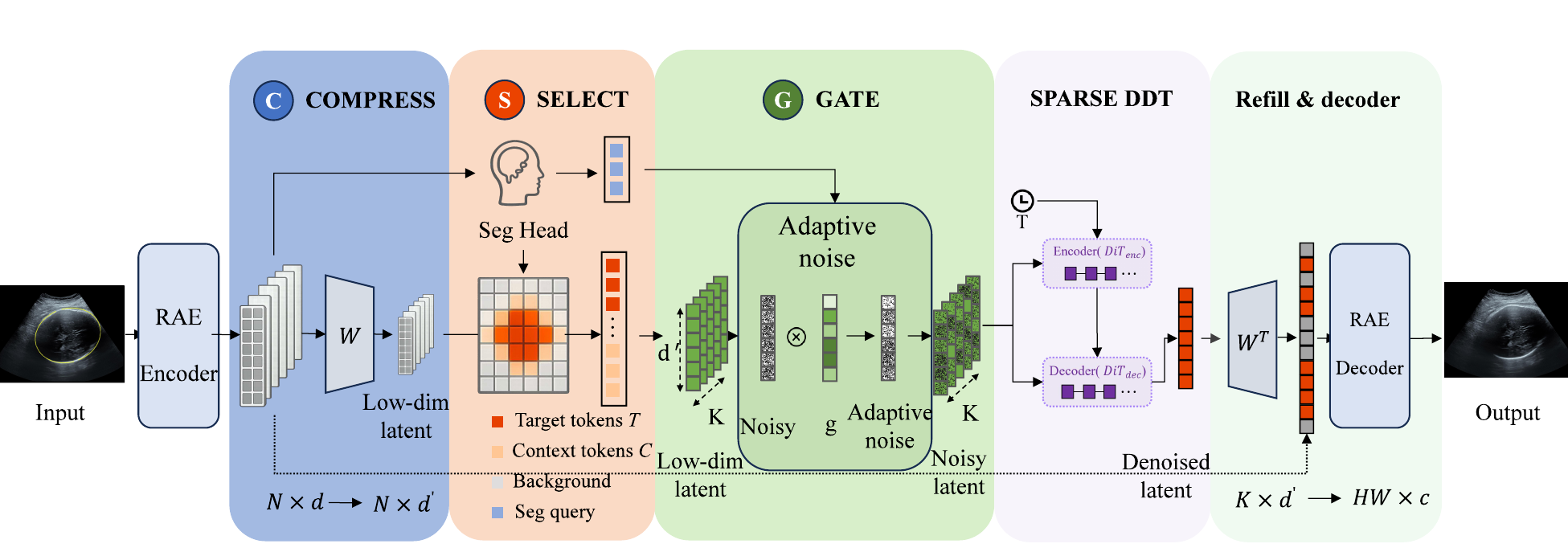}
    \caption{Overview of CSG. A frozen domain-adapted MAE encoder produces
        high-dimensional tokens. Compression projects them into a compact latent
        space; Selection identifies target and context tokens; Gating
        constructs channel-wise gated noise; the sparse DDT denoiser iteratively
        denoises the selected latent tokens. The denoised tokens are projected
        back and blended with the input latent (dotted path) before RAE
        decoding.}
    \label{fig:pipeline}
\end{figure*}

\section{Related Work}

\subsection{Medical Image Annotation Removal}

Clinical labels, calipers, arrows, and contours obscure anatomy and induce
shortcut cues \cite{yao2020thyroid,chen2023ovarian,bunnell2024busclean}, while
simple masking can leave spatial artifacts that retain confounding cues
\cite{mikolaj2023removing}. Existing approaches span mask-conditioned
inpainting, pixel-space removal, and latent-space restoration.

MI-GAN and latent-diffusion inpainting exemplify mask-conditioned inpainting,
where inaccuracies in the supplied mask can propagate to restoration
\cite{sargsyan2023migan,rombach2022sd}. EraseNet and EnsNet perform
pixel-space removal, where dense coupling of localization and completion risks
under-segmentation (residual annotations), over-segmentation (altered clean
background), and discontinuous textures or blurred low-contrast boundaries
\cite{liu2020erasenet,zhang2019ensnet}. For latent-space restoration, Echo-DM
removes ultrasound markers via mask-free conditional latent diffusion with
region-aware fusion, yet denoises the full latent grid without latent-channel compression,
token sparsification, or channel-wise noise control \cite{wang2027echodm}. In
contrast, CSG treats
annotation removal as a hierarchical restoration-capacity-allocation problem:
compression constructs a compact latent space, selection directs computation to
affected regions, and gating adapts channel-wise restoration strength for
efficient local restoration.

\subsection{Latent Representations for Diffusion Restoration}

Latent diffusion performs iterative denoising in encoded representations,
reducing the spatial cost of image restoration
\cite{kingma2014vae,rombach2022sd}. Decoupled Diffusion Transformer (DDT)~\cite{peebles2023dit,wang2025ddt} further processes the encoded patch
tokens with a decoupled design. Although compact VAE
latents are computationally efficient, they may discard weak textures and local
boundaries needed for medical image reconstruction.

Representation Autoencoders (RAEs) replace conventional VAE latents with
pretrained visual features and a learned decoder, improving reconstruction
fidelity but increasing DDT projection and attention costs
\cite{zheng2025rae}. Because these visual encoders are pretrained on natural
images, they may not adequately capture the low-contrast textures and
modality-specific structures prevalent in medical imaging, motivating medical
domain adaptation and selective feature distillation \cite{wang2026pads}. RAEv2 improves latent modeling by aggregating late encoder
layers and aligning the representation
\cite{singh2026raev2}, yet its features remain high-dimensional. In CSG, a PCA-inspired tied linear projection~\cite{baldi1989neural} is
applied to the RAE features before diffusion, providing the DDT with a compact
latent interface while preserving the richer representation.

\subsection{Spatial Conditioning for Localized Diffusion}

Localized diffusion-based image modification typically relies on an explicit
mask or auxiliary structural condition. RePaint uses a mask to reinject known
content during reverse diffusion \cite{lugmayr2022repaint,couairon2023diffedit}; latent-diffusion
inpainting and BrushNet condition the denoiser on a mask and masked image,
using direct conditioning or a separate branch
\cite{rombach2022sd,ju2024brushnet}; and ControlNet injects structural guidance---such as instance segmentation
maps---through an auxiliary branch
\cite{zhang2023controlnet,wang2026instadrive}. However, these designs all
require a suitable condition at inference.

DiffWR predicts a binary watermark mask for full-image DDPM removal
\cite{tang2025diffwr} and Echo-DM denoises the full latent grid for
ultrasound marker removal \cite{wang2027echodm}, neither exploiting spatially sparse
denoising, whereas SIGE~\cite{li2022sige} restricts convolutional updates to
edited regions given an external edit mask. CSG instead derives soft annotation scores from the
input to select target and context tokens for sparse DiT computation without
requiring a test-time mask, substantially reducing diffusion computation and
peak memory usage.

\subsection{Spatially Adaptive Channel-wise Noise Gating}

Partial-noising methods control edit strength globally~\cite{meng2022sdedit}
or via user-supplied spatial strength maps~\cite{levin2025diffdiff}.
Channel-level controls in diffusion further vary perturbation schedules,
modulate noise estimates, or route internal features. Choi et al. assign distinct noise schedules to predefined channel groups in
multi-modal inverse rendering \cite{choi2025cwnoise}. MCM predicts
spatially aligned affine parameters from external two-dimensional conditions to
modulate the denoiser's noise estimate at each timestep
\cite{ham2023mcm}. Denoising Task Routing masks internal network
channels according to the timestep, routing feature pathways rather than
controlling the diffusion noise itself \cite{park2024dtr,park2024switchdit}.
Thus, they depend on predefined groups, external conditions, or the global
timestep.

CSG instead applies spatially adaptive, channel-wise noise gating to Gaussian
noise on selected latent tokens before DiT denoising, controlling each
token-channel noise magnitude directly from the input without user strength
maps, fixed schedules, external conditions, or timestep routing.

\section{Method}

\subsection{Problem Formulation and Framework Overview}

Given an annotated medical image
\(\mathbf{x}^{m}\in\mathbb{R}^{H\times W\times C}\), CSG aims to recover its
corresponding clean image \(\mathbf{x}^{c}\) by reconstructing anatomy obscured
by clinical annotations while preserving the background.

Figure~\ref{fig:pipeline} illustrates the CSG pipeline. A medical-domain MAE
encoder~\cite{he2022masked} \(E\) produces high-dimensional tokens, which are
projected by \(\mathbf{W}\) into the compact latent space of the sparse DDT
denoiser~\cite{wang2025ddt}. The segmentation head and Channel Gate jointly
select restoration tokens and determine channel-wise noise strengths. The
sparse DDT then denoises the selected compact latent tokens. The recovered
latent is refitted, blended with the latent of the annotated input, and decoded by the
fine-tuned RAE decoder \(D\) to produce \(\hat{\mathbf{x}}^{c}\).

Unlike mask-concatenation methods, CSG coordinates spatial computation and
channel-wise perturbation: the segmentation head provides an initial spatial
selection, while the Channel Gate both augments the selected token support and
determines channel-wise noise strengths.

\subsection{Domain-Adapted Autoencoder and Learned Latent Compression}

We first adapt the MAE encoder \(E\) to medical images. With the encoder
fixed, we subsequently fine-tune the RAE decoder \(D\) for reconstruction.
Details of the domain adaptation are provided in the supplementary material.
The encoder produces high-dimensional tokens:
\[
    \mathbf{z}^{h}=E(\mathbf{x})\in\mathbb{R}^{N\times d},
\]
where \(N\) is the number of spatial tokens and \(d\) is the encoder channel
dimension. To reduce the denoiser width and computational cost, we learn a
projector \(\mathbf{W}\in\mathbb{R}^{d\times d'}\), where \(d'<d\). The compact latent and its lifted representation are
\begin{equation}
    \mathbf{z}^{\ell}=\mathbf{z}^{h}\mathbf{W},
    \qquad
    \widetilde{\mathbf{z}}^{h}
    =\mathbf{z}^{\ell}\mathbf{W}^{\top}.
    \label{eq:compression}
\end{equation}
Thus, the projection and lifting operations share a single learnable matrix;
the lifting direction uses its transpose. To preserve the fidelity
of the compressed representation, we impose an auxiliary reconstruction constraint
between the lifted representation and the original encoder representation:
\begin{equation}
    \mathcal{L}_{\mathrm{proj}}=
    \left\|\mathbf{z}^{h}\mathbf{W}\mathbf{W}^{\top}-\mathbf{z}^{h}\right\|_2^2.
    \label{eq:proj}
\end{equation}

After the projector has been learned, we apply channel-wise normalization in the
compressed space:
\begin{equation}
    \bar{\mathbf{z}}^{\ell}=\operatorname{Norm}(\mathbf{z}^{\ell}).
    \label{eq:norm}
\end{equation}
The projector is learned in a separate
representation-reconstruction stage and then kept fixed.

\subsection{Annotation-Aware Sparse Token Selection}

Medical image de-annotation is spatially localized: most tokens belong to
unaffected background regions and do not require restoration. We therefore use
sparse token selection to restrict DDT computation to annotation-relevant
regions, reducing computational cost and avoiding unnecessary perturbation of the
background. We train a lightweight query-conditioned segmentation head \(S\) on
features from the frozen encoder \(E\). For an annotated image \(\mathbf{x}^{m}\),
the encoder produces high-dimensional token features and a class token:
\[
    (\mathbf{z}^{h,m},\mathbf{c})=E(\mathbf{x}^{m}).
\]
Let \(\Phi(\mathbf{z}^{h,m})\) denote the dense multi-scale feature readout. An
MLP \(S_{\mathrm{proj}}\) maps the class token to a segmentation
query:
\begin{equation}
    \mathbf{q}_{\mathrm{seg}}=S_{\mathrm{proj}}(\mathbf{c}).
    \label{eq:seg_query}
\end{equation}
A query-conditioned decoder \(S_{\mathrm{dec}}\) fuses the multi-scale
features with \(\mathbf{q}_{\mathrm{seg}}\) to predict the pixel-level annotation map:
\[
    \mathbf{p}=
    \operatorname{sigmoid}\!\left(
    S_{\mathrm{dec}}\bigl(\Phi(\mathbf{z}^{h,m}),\mathbf{q}_{\mathrm{seg}}\bigr)
    \right)\in[0,1]^{H\times W}.
\]
The segmentation query \(\mathbf{q}_{\mathrm{seg}}\) is reused by the Channel
Gate. The segmentation head is supervised by the pixel-level ground-truth
annotation mask using binary cross-entropy and Dice losses.

For sparse token selection, let \(\Omega_i\) denote the image region associated
with token \(i\). We aggregate the pixel-level prediction to the latent token
grid using max-pool semantics:
\[
    s_i=\max_{u\in\Omega_i}p(u),
    \qquad
    \mathcal{T}_{\mathrm{seg}}=\{i:s_i>\theta_s\}.
\]
The resulting set \(\mathcal{T}_{\mathrm{seg}}\) provides an initial selection of
annotation-affected tokens. However, selecting only these tokens may be overly
narrow and discard neighboring anatomical context needed for faithful
restoration. We therefore augment the target set with content-adaptive selection
from the Channel Gate. The final target set and latent context region are defined
in the next subsection.
\subsection{Adaptive Noise Gating}

To align channel-wise noise allocation with pixel-level annotation localization, we
supervise the Channel Gate with the annotation mask. This guides the gate to
assign larger channel-wise noise strengths to tokens associated with annotation
regions. Noise strengths are then estimated for all token-channel pairs from the
high- and low-dimensional token features together with the segmentation query.

For the annotated input, the compressed tokens are
\(\mathbf{z}^{\ell,m}=\mathbf{z}^{h,m}\mathbf{W}\); the superscript \(m\)
denotes features derived from \(\mathbf{x}^{m}\). Using the segmentation query
\(\mathbf{q}_{\mathrm{seg}}\) from Eq.~\ref{eq:seg_query}, we form
dimension-aligned conditioning embeddings \(\mathbf{c}_h\in\mathbb{R}^{d}\) and
\(\mathbf{c}_l\in\mathbb{R}^{d'}\) for the high- and low-dimensional token
features, respectively. The gate then evaluates every token \(i\) as
\begin{equation}
    \begin{aligned}
        \mathbf{g}_i & =
        \operatorname{sigmoid}\!\left(
        \frac{1}{2}\left[
                       \Gamma_h([\mathbf{z}^{h,m}_i,\mathbf{c}_h])\right.\right.\\[-2pt]
                       &\left.\left.\qquad+
                       \Gamma_l([\mathbf{z}^{\ell,m}_i,\mathbf{c}_l])
                       \right]\right)\in[0,1]^{d'},
    \end{aligned}
    \label{eq:gate}
\end{equation}
where \(\Gamma_h\) and \(\Gamma_l\) map the concatenated token-conditioning pairs to
\(d'\)-dimensional channel-wise gate logits.

We next inject noise into the normalized compact latent of the annotated input.
Applying Eq.~\ref{eq:norm} gives
\(\bar{\mathbf{z}}^{\ell,m}=\operatorname{Norm}(\mathbf{z}^{\ell,m})\). For
each token \(i\), we sample \(\boldsymbol{\epsilon}_i\sim
\mathcal{N}(\mathbf{0},\mathbf{I})\) and scale its channel-wise noise strength by
the predicted gate \(\mathbf{g}_i\):
\begin{equation}
    \bar{\mathbf{z}}^{\mathrm{noisy}}_i=
    \bar{\mathbf{z}}^{\ell,m}_i
    +t_{\mathrm{shift}}\mathbf{g}_i\odot\boldsymbol{\epsilon}_i,
    \label{eq:noisy}
\end{equation}
Applying Eq.~\ref{eq:noisy} to all tokens gives the full noisy latent
\(\bar{\mathbf{z}}^{\mathrm{noisy}}\). At inference, we set the DDT sampling
start time to \(t_0=0.999\).
Thus, the Channel Gate controls the channel-wise noise strength injected into
the latent of the annotated input.

To train the gate, we fix \(t_{\mathrm{shift}}=1\) in Eq.~\ref{eq:noisy} and
use a lightweight pretrained pixel-space decoder to map latent tokens back to
the pixel domain. Let \(\hat{\mathbf{x}}^g(u)\) and
\(\hat{\mathbf{x}}^f(u)\) denote its predictions from the gated latent in
Eq.~\ref{eq:noisy} and the fully noised endpoint
\(\mathbf{g}_i=\mathbf{1}\), respectively. Let \(\mathbf{x}^m(u)\) denote the
annotated image at pixel location \(u\). The
ground-truth annotation mask partitions the pixel domain into the annotation region
\(\mathcal{M}\), the pixel-space transition region \(\mathcal{R}\), and the background
\(\mathcal{B}\). A hard transition from annotation removal to background preservation
can cause boundary discontinuities and perturb nearby anatomy. We therefore use
the pixel-space transition region to provide smooth intermediate supervision. We define a
region-aware pixel target \(\mathbf{y}(u)\) for the gated prediction, encouraging
full removal-oriented noise within the annotation region, a smoothly interpolated
target in the pixel-space transition region, and preservation of the background:
\begin{equation}
    \mathbf{y}(u)=
    \begin{cases}
        \hat{\mathbf{x}}^f(u),                             & u\in\mathcal{M}, \\
        (1-\rho)\mathbf{x}^m(u)+\rho\hat{\mathbf{x}}^f(u), & u\in\mathcal{R}, \\
        \mathbf{x}^m(u),                                   & u\in\mathcal{B},
    \end{cases}
    \label{eq:target}
\end{equation}
Thus, \(\mathbf{y}(u)\) specifies the desired pixel target at location \(u\).
We train the Channel Gate with the following region-weighted objective:
\begin{equation}
    \begin{aligned}
        \mathcal{L}_{\mathrm{CG}}=\  &
        \frac{\lambda_{\mathcal{M}}}{|\mathcal{M}|}
        \sum_{u\in\mathcal{M}}
        \left\|\hat{\mathbf{x}}^g(u)-\mathbf{y}(u)\right\|_1                        \\
                                     & +\frac{\lambda_{\mathcal{R}}}{|\mathcal{R}|}
        \sum_{u\in\mathcal{R}}
        \left\|\hat{\mathbf{x}}^g(u)-\mathbf{y}(u)\right\|_1                        \\
                                     & +\frac{\lambda_{\mathcal{B}}}{|\mathcal{B}|}
        \sum_{u\in\mathcal{B}}
        \left\|\hat{\mathbf{x}}^g(u)-\mathbf{y}(u)\right\|_1.
    \end{aligned}
    \label{eq:lcg}
\end{equation}
Here, \(\rho\) controls interpolation in the pixel-space transition region and
\(\lambda_{\mathcal{M}}\), \(\lambda_{\mathcal{R}}\), and
\(\lambda_{\mathcal{B}}\) are region weights.
Equation~\ref{eq:lcg} is the primary objective for Channel Gate training;
details of additional auxiliary regularizers are provided in the supplementary
material.

Beyond noise modulation, the Channel Gate also supports sparse token selection
at inference. We aggregate its channel-wise values as
\(\bar{g}_i=d'^{-1}\sum_{c=1}^{d'}g_{i,c}\), and define the final target and
latent context region as
\[
    \mathcal{T}=\mathcal{T}_{\mathrm{seg}}\cup\{i:\bar{g}_i>\theta_g\},
    \qquad
    \mathcal{C}=\mathrm{dil}(\mathcal{T},r)\setminus\mathcal{T},
\]
where \(\theta_g\) is the gate threshold and \(\mathrm{dil}(\cdot,r)\) denotes
morphological dilation with radius \(r\). Thus, \(\mathcal{C}\) is the latent
context region surrounding \(\mathcal{T}\). Like \(\mathcal{R}\), it is
constructed by dilation, but retains neighboring context for sparse denoising. Only tokens in
\(\mathcal{T}\cup\mathcal{C}\) are passed to the sparse DDT denoiser.
\subsection{Staged Training}

CSG uses a staged modular training strategy:
\begin{enumerate}
    \item \textbf{Representation learning.} We first adapt the MAE encoder
          \(E\) to medical images. With \(E\) fixed, we then fine-tune the RAE
          decoder \(D\) and learn the projector \(\mathbf{W}\) through
          representation reconstruction.
    \item \textbf{Segmentation head and adaptive noise gate training.} The segmentation
          head is trained first with \(E\) frozen. It is then kept fixed, together
          with \(E\) and \(\mathbf{W}\), while the adaptive noise gate is trained
          using the region-aware restoration objective (Eq.~\ref{eq:lcg}).
    \item \textbf{Sparse DDT denoiser training.} With all preceding modules frozen,
          the sparse DDT denoiser is subsequently trained to reconstruct the clean
          latent from the gated noisy latent of the annotated input using the reconstruction
          objective defined below.
\end{enumerate}

For sparse DDT training, we map the denoised compact latent and the compact latent
of the annotated input to the
decoder space by denormalizing and lifting them with \(\mathbf{W}^{\top}\), as
in Eq.~\ref{eq:compression}. The resulting latents are denoted by
\(\mathbf{z}^{\mathrm{denoised}}\) and \(\mathbf{z}^{m}\), respectively. Let
\(\mathbf{m}_{\mathrm{dec}}\) denote the
binary latent-grid mask that is one on \(\mathcal{T}\cup\mathcal{C}\) and zero
elsewhere. We blend the two latents as
\begin{equation}
    \mathbf{z}^{\mathrm{blend}}=
    \mathbf{m}_{\mathrm{dec}}\odot\mathbf{z}^{\mathrm{denoised}}
    +(1-\mathbf{m}_{\mathrm{dec}})\odot\mathbf{z}^{m}.
    \label{eq:blend}
\end{equation}

Let \(\mathbf{z}^{h,\mathrm{clean}}=E(\mathbf{x}^{c})\) denote the
high-dimensional clean latent, and let \(\mathcal{M}_{h}\) be the support of
the ground-truth annotation mask on the latent grid. The annotation-region
reconstruction loss on the final blended latent is:
\begin{equation}
    \mathcal{L}_{\mathrm{DDT}}=
    \frac{1}{d\,|\mathcal{M}_{h}|}
    \sum_{i\in\mathcal{M}_{h}}\sum_{j=1}^{d}
    \left(\mathbf{z}^{\mathrm{blend}}_{i,j}
    -\mathbf{z}^{h,\mathrm{clean}}_{i,j}\right)^2,
    \label{eq:ddt_loss}
\end{equation}
The same loss is applied with a separate weight to the ground-truth latent
context region \(\mathcal{C}_{h}=\mathrm{dil}(\mathcal{M}_{h},r_h)
\setminus\mathcal{M}_{h}\), where \(r_h\) is the fixed dilation radius used to
define the training context region. The
sparse DDT denoiser is trained over the full multi-step denoising chain.

\subsection{Inference}

During inference, the annotated image is processed by \(E\), \(\mathbf{W}\), the
segmentation head, and the adaptive noise gate to obtain the selected token
support \(\mathcal{T}\cup\mathcal{C}\). The sparse DDT denoiser initializes
its trajectory from \(\bar{\mathbf{z}}^{\ell}_{t_0}=
\bar{\mathbf{z}}^{\mathrm{noisy}}\), where \(t_0=0.999\), and integrates
its denoising schedule to zero:
\begin{equation}
    \begin{aligned}
        \bar{\mathbf{z}}^{\ell}_{t_{k+1}} & =
        \bar{\mathbf{z}}^{\ell}_{t_k}-(t_k-t_{k+1})
        \,\mathbf{d}_{\theta}(\bar{\mathbf{z}}^{\ell}_{t_k},t_k), \\
                                          & \qquad t_K=0.
    \end{aligned}
    \label{eq:ode}
\end{equation}
where \(\mathbf{d}_{\theta}\) denotes the denoising direction predicted by the
sparse DDT denoiser. The final latent is blended according to
Eq.~\ref{eq:blend} and decoded by \(D\) to produce the annotation-free image.

\section{Experiments}

\begin{table*}[t]
    \centering

    \small
    \begin{tabular*}{\textwidth}{@{\extracolsep{\fill}}lrrrrrr}
        \toprule
        Method
        & PSNR$_{\mathrm{ROI}}\!\uparrow$ & SSIM$_{\mathrm{ROI}}\!\uparrow$ & LPIPS$_{\mathrm{ROI}}\!\downarrow$
        & PSNR$\uparrow$ & SSIM$\uparrow$ & LPIPS$\downarrow$ \\
        \midrule
        AMIR~\citep{yang2024amir}         & 18.10 & 0.427 & 0.585 & 36.62 & 0.983 & 0.032 \\
        MIGAN~\citep{sargsyan2023migan}   & 23.44 & 0.661 & 0.300 & 41.38 & 0.987 & 0.019 \\
        pix2pix~\citep{pix2pix2017}       & 19.37 & 0.549 & 0.514 & 27.19 & 0.897 & 0.235 \\
        SD1.5~\citep{rombach2022sd}       & 20.47 & 0.695 & 0.207 & 29.11 & 0.902 & 0.056 \\
        SD2~\citep{rombach2022sd}         & 19.50 & 0.591 & 0.253 & 29.59 & 0.867 & 0.043 \\
        TMIM~\citep{wang2024tmim}      & 25.51 & 0.649 & 0.214 & 39.56 & 0.989 & 0.016 \\
        ViTEraser~\citep{peng2024viteraser} & 28.46 & 0.800 & 0.187
        & 31.87 & 0.966 & 0.062 \\
        \midrule
        \textbf{CSG} & \textbf{30.62} & \textbf{0.891} & \textbf{0.101}
        & 44.75 & 0.989 & 0.013 \\
        \bottomrule
    \end{tabular*}
    \normalsize
    \caption{Main results on ultrasound. ROI and global PSNR/SSIM/LPIPS are
        reported. Best ROI results are shown in bold. CSG retains the input
        pixels outside the predicted restoration region.}
    \label{tab:main_us}
\end{table*}

\subsection{Experimental Setup}
\paragraph{Datasets.} We evaluate four modalities: real hospital ultrasound data
with authentic clinical annotations, and public CT~\citep{bilic2023liver,kavur2021chaos,ma2020covid19ct},
MRI~\citep{dantonoli2024totalsegmentator}, and X-ray~\citep{zawacki2019siim}
datasets with controlled synthetic annotations added under a shared protocol. The ultrasound set contains 25,594/400/1,000
pairs, while the multimodal set contains 32,383/6,258/3,000 train,
validation, and test pairs. The ultrasound set uses real in-device annotations from GE, Philips, Mindray,
and Siemens.

\paragraph{Implementation details.} The encoder is a domain-adapted MAE encoder with a ViT-B configuration.
The RAE decoder also uses the
ViT-B configuration, and the denoiser uses a DiT-B variant equipped with a lightweight, wide DDT head. We use the fixed latent projection
configuration \(d=768\) and \(d'=384\).

\paragraph{Evaluation metrics.} Annotation removal is typically performed
offline when curating historical clinical archives for downstream model
development. Accordingly, we prioritize restoration fidelity while retaining
computational efficiency for scalable processing. The ROI comprises pixels
labeled as annotations in the ground-truth mask; since the restoration target
is spatially localized, PSNR$_{\mathrm{ROI}}$ and SSIM$_{\mathrm{ROI}}$ are
our primary metrics; global PSNR and SSIM are
secondary checks of background preservation. Images with SSIM above 0.95 are
generally visually indistinguishable from their originals~\cite{flynn2013image};
lower global SSIM may therefore signal undesirable changes outside the ROI.

\subsection{Main Results}
\begin{figure*}[t]
    \centering
    \includegraphics[width=\textwidth]{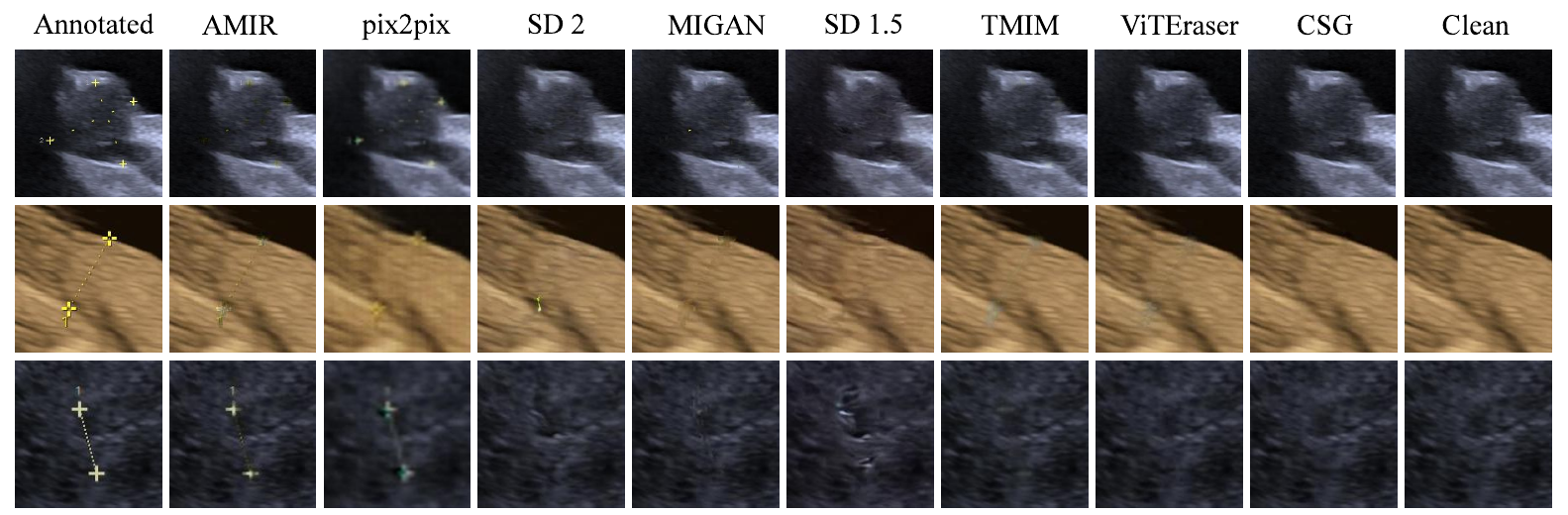}
    \caption{Representative qualitative comparisons on clinical ultrasound.}
    \label{fig:qualitative}
\end{figure*}

Table~\ref{tab:main_us} shows that CSG achieves the best results on both the
annotation ROI and the global metrics. Despite variations in image appearance and
annotation style across devices, CSG remains robust. Figure~\ref{fig:qualitative}
provides qualitative comparisons. pix2pix and SD2 visibly alter the background
while leaving residual annotations. SD1.5 produces pronounced artifacts in the
third example, whereas ViTEraser leaves residual annotation traces in the
second. In contrast, CSG removes annotations while preserving surrounding
anatomical structures.

Table~\ref{tab:main} reports results on the jointly trained CT, MRI, and X-ray
benchmark. CSG achieves the best PSNR$_{\mathrm{ROI}}$ and
SSIM$_{\mathrm{ROI}}$ across all three modalities, demonstrating effective
cross-modal generalization. Most global SSIM values exceed 0.95; therefore,
ROI metrics provide the more informative comparison.

\begin{table*}[t]
    \centering

    \small
    \setlength{\tabcolsep}{1pt}
    \begin{tabular*}{\textwidth}{@{\extracolsep{\fill}}l*{12}{r}}
        \toprule
        & \multicolumn{4}{c}{CT}
        & \multicolumn{4}{c}{MRI}
        & \multicolumn{4}{c}{X-ray} \\
        \cmidrule(lr){2-5}\cmidrule(lr){6-9}\cmidrule(lr){10-13}
        Method
        & PSNR$_{\mathrm{ROI}}\!\uparrow$ & SSIM$_{\mathrm{ROI}}\!\uparrow$
        & PSNR$\uparrow$ & SSIM$\uparrow$
        & PSNR$_{\mathrm{ROI}}\!\uparrow$ & SSIM$_{\mathrm{ROI}}\!\uparrow$
        & PSNR$\uparrow$ & SSIM$\uparrow$
        & PSNR$_{\mathrm{ROI}}\!\uparrow$ & SSIM$_{\mathrm{ROI}}\!\uparrow$
        & PSNR$\uparrow$ & SSIM$\uparrow$ \\
        \midrule
        AMIR
        & 29.70 & 0.735 & 55.17 & 0.998
        & 26.25 & 0.775 & 50.03 & 0.998
        & 20.47 & 0.371 & 44.96 & 0.996 \\
        MIGAN
        & 17.26 & 0.273 & 42.35 & 0.994
        & 16.19 & 0.461 & 39.39 & 0.994
        & 16.46 & 0.316 & 40.69 & 0.995 \\
        pix2pix
        & 21.29 & 0.380 & 36.32 & 0.914
        & 22.04 & 0.584 & 34.88 & 0.958
        & 23.14 & 0.551 & 34.57 & 0.941 \\
        SD1.5
        & 21.90 & 0.519 & 36.18 & 0.937
        & 19.80 & 0.471 & 30.70 & 0.867
        & 26.22 & 0.660 & 37.84 & 0.954 \\
        SD2
        & 22.24 & 0.526 & 37.27 & 0.950
        & 20.45 & 0.490 & 31.19 & 0.906
        & 25.65 & 0.650 & 37.34 & 0.954 \\
        TMIM
        & 29.44 & 0.735 & 45.82 & 0.992
        & 24.73 & 0.721 & 42.80 & 0.993
        & 23.78 & 0.473 & 42.20 & 0.990 \\
        ViTEraser
        & 24.60 & 0.512 & 40.26 & 0.958
        & 23.02 & 0.627 & 38.77 & 0.983
        & 22.98 & 0.400 & 35.37 & 0.958 \\
        \midrule
        \textbf{CSG}
        & \textbf{33.83} & \textbf{0.897} & 43.48 & 0.984
        & \textbf{27.13} & \textbf{0.800} & 42.12 & 0.989
        & \textbf{29.39} & \textbf{0.800} & 40.78 & 0.970 \\
        \bottomrule
    \end{tabular*}
    \normalsize
    \caption{Main results on CT, MRI, and X-ray (ROI and global PSNR/SSIM).
        Best ROI results are shown in bold. CSG uses direct decoder outputs;
        cross-modal LPIPS is reported in the supplementary material.}
    \label{tab:main}
\end{table*}

\subsection{Ablation Studies}

\noindent\textbf{Ablation protocol.}
Unless otherwise stated, every ablation is trained for 40 epochs, conducted on the real clinical ultrasound annotation dataset using the
same paired train/validation split and evaluation protocol, and evaluated
on the validation set. Each controlled ablation changes only the factor
named in its table while holding all other components fixed.

\begingroup
\centering
\begin{minipage}{\columnwidth}
    \centering
    \small
    \setlength{\tabcolsep}{2pt}
    \begin{tabular}{lrrrr}
        \toprule
        Variant
                        & PSNR$_{\mathrm{ROI}}\!\uparrow$
                        & SSIM$_{\mathrm{ROI}}\!\uparrow$
                        & PSNR$\uparrow$
                        & SSIM$\uparrow$                                                       \\
        \midrule
        Plain           & 29.28                         & 0.872          & 34.13 & 0.956 \\
        +C              & 29.16                         & 0.875          & 32.53 & 0.936 \\
        +C+S            & 28.16                         & 0.859          & 36.79 & 0.985 \\
        \textbf{+C+S+G} & \textbf{29.31}                & \textbf{0.875}
                        & \textbf{36.91}                & \textbf{0.986}                    \\
        \bottomrule
    \end{tabular}
    \normalsize
    \captionof{table}{Component ablation results. Best results are shown in bold.}
    \label{tab:efficiency}
\end{minipage}
\par
\endgroup

Plain performs full-grid noise injection and DDT denoising without latent
compression. With learned latent compression (+C), the DDT operates in the
compact latent space while largely preserving ROI quality:
PSNR$_{\mathrm{ROI}}$ changes only marginally and SSIM$_{\mathrm{ROI}}$
slightly improves. This indicates that the compact
latent preserves annotation-relevant information. With segmentation-guided
sparse token selection (+C+S), denoising concentrates on predicted annotation
regions, substantially improving global PSNR and SSIM. However, some
tokens associated with annotations are missed by the selection, leaving annotation regions
unprocessed and reducing ROI performance. Finally, the Channel Gate (+C+S+G)
expands the selected support beyond the segmentation prediction, improving
token-selection recall (reported in the supplementary material), and allocates channel-wise
noise strength adaptively. Together, these effects enable the sparse DDT to
better remove annotations, yielding the best global and ROI results.

\begingroup
\centering
\begin{minipage}{\columnwidth}
    \centering
    \small
    \setlength{\tabcolsep}{2pt}
    \begin{tabular}{lrrrr}
        \toprule
        Variant & DDT GFLOPs/step$\downarrow$ & FLOPs$\downarrow$ & Memory$\downarrow$ & Inference$\uparrow$ \\
        \midrule
        Plain   & 387.754                     & 21.413            & 7.484              & 2.275               \\
        +C      & 380.695                     & 21.065            & 7.190              & 2.499               \\
        +C+S    & \textbf{4.224}              & \textbf{2.598}    & 4.022              & \textbf{7.276}      \\
        +C+S+G  & 6.398                       & 2.687             & \textbf{3.978}     & 6.692               \\
        \bottomrule
    \end{tabular}
    \normalsize
    \captionof{table}{Computational cost on 1024px inputs. FLOPs (TFLOPs) is
        the full-model cost of one encoder pass, 50 DDT steps, and one decoder
        pass. Memory (GB) is
        batch-size-one peak training memory (max reserved across the two
        GPUs); inference (img/s) is throughput at batch size 8. Best results
        are shown in bold.}
    \label{tab:inference}
\end{minipage}
\par
\endgroup

Table~\ref{tab:inference} shows that sparse token selection (\textbf{S}) is
the primary driver of efficiency, reducing DDT cost by nearly two orders of
magnitude by restricting computation to annotation-relevant regions. The
compact latent projection (\textbf{C}) contributes a smaller additional
reduction. The adaptive noise gate (\textbf{G}) adds negligible overhead, yet
substantially improves ROI quality (Table~\ref{tab:efficiency}) by expanding
the selected set with Channel-Gate tokens and adapting noise strength per
channel among the selected tokens.

\noindent\textbf{Representation-level analysis.}
We evaluate representation quality independently of the DDT stage by
training the RAE decoder on different frozen encoder features, measuring
reconstruction fidelity rather than annotation removal quality. At matched
resolution, the domain-adapted MAE clearly outperforms DINOv2 on both clean and
annotated-image reconstruction, and aggregating the last four encoder
layers (as in RAEv2) yields no consistent advantage over the single-layer
representation.

\begingroup
\centering
\begin{minipage}{\columnwidth}
    \centering
    \small
    \setlength{\tabcolsep}{1pt}
    \begin{tabular}{lccrr}
        \toprule
        Encoder            & Res.                             & Aggr.  & Clean                            & Annotation  \\
        \cmidrule(lr){4-5}
                           &                                  &        & \shortstack{PSNR/SSIM$\uparrow$}
                           & \shortstack{PSNR/SSIM$\uparrow$}                                                           \\
        \midrule
        DINOv2             & 512                              & --     & 27.15/0.843                      & 26.42/0.837 \\
        Domain-adapted MAE & 512                              & --     & 42.90/0.994                      & 40.94/0.993 \\
        \midrule
        Domain-adapted MAE & 1024                             & --     & 42.56/0.993                      & 41.22/0.993 \\
        Domain-adapted MAE & 1024                             & L8--11 & 42.55/0.994                      & 41.21/0.993 \\
        \bottomrule
    \end{tabular}
    \normalsize
    \captionof{table}{Encoder comparison using the RAE decoder. Clean and
        Annotation columns report global reconstruction metrics. Each entry
        is PSNR/SSIM.}
    \label{tab:encoder}
\end{minipage}
\par
\endgroup

\noindent\textbf{Adaptive noise gating validation.}
We evaluate the effect of applying a lower bound $g_{\min}$ to the predicted
gate values for selected tokens.
\(\mathbf{g}_{\mathrm{eff}}=\max(\mathbf{g},\,g_{\min})\).
For each $g_{\min}$, we retrain the DDT separately while keeping the encoder,
projector, segmentation head, and Channel Gate fixed.
Here $g_{\min}{=}0$ leaves the learned gate unchanged (ours); larger
$g_{\min}$ overrides low gate values toward stronger and more uniform noise;
and $g_{\min}{=}1$ forces every selected channel to full noise, removing
channel selectivity. Table~\ref{tab:gate_min} shows that the free adaptive
gate ($g_{\min}{=}0$) achieves the best global and ROI performance, whereas
uniform full-noise injection ($g_{\min}{=}1$) yields the worst ROI performance.
Thus, imposing a uniform noise floor does not improve over the learned
channel-wise allocation.

\begingroup
\centering
\begin{minipage}{\columnwidth}
    \centering
    \small
    \setlength{\tabcolsep}{1pt}
    \begin{tabular}{crrrr}
        \toprule
        $g_{\min}$ & PSNR$_{\mathrm{ROI}}\!\uparrow$
                   & SSIM$_{\mathrm{ROI}}\!\uparrow$
                   & PSNR$\uparrow$                  & SSIM$\uparrow$                  \\
        \midrule
        0 (ours)
                   & \textbf{29.31}                  & \textbf{0.875}
                   & 36.91                           & 0.986                           \\
        0.25
                   & 28.94                           & 0.874          & 36.84 & 0.986 \\
        0.5
                   & 28.85                           & 0.873          & 36.75 & 0.986 \\
        0.75
                   & 29.01                           & \textbf{0.875} & 36.83 & 0.986 \\
        1
                   & 28.84                           & 0.872          & 36.80 & 0.986 \\
        \bottomrule
    \end{tabular}
    \normalsize
    \captionof{table}{Channel-wise adaptivity ablation by varying the gate
        lower bound $g_{\min}$. ROI and global metrics are reported.}
    \label{tab:gate_min}
\end{minipage}
\par
\endgroup

\section{Conclusion}

This work revisits medical image de-annotation from the perspective of
restoration capacity allocation. Rather than treating localized erasure as
either mask-dependent inpainting or uniform full-grid diffusion, CSG shows
that high-fidelity local restoration does not require spending uniform
computation across every pixel, token, and latent channel. By pairing latent compression with annotation-guided sparse selection and
channel-wise noise modulation, a diffusion transformer can restore occluded
anatomy from domain-adapted representations without wasting denoising capacity
on unannotated background. Across real clinical ultrasound and
multimodal benchmarks, this design reconciles restoration quality with
practical efficiency, suggesting a general principle for localized generative
restoration beyond medical de-annotation.

\subsection{Limitations}
CSG currently relies on paired clean--annotated images during training, and
our cross-modal evaluation uses synthetic annotations on CT, MRI, and X-ray.
Extending the framework to unpaired or weakly supervised training and
validating on real multi-center cross-modal archives are promising directions
for future work.

\section*{Acknowledgments}
This work was supported by the National Key Research and Development Program of China (Grant No. 2023YFC2705701), the Beijing Kanghua Foundation for the Development of Traditional Chinese and Western Medicine (Grant No. KY20260428001-3), the National Natural Science Foundation of China (Grants No. 62476204 and No. 62271357), the Natural Science Foundation of Hubei Province (Grant No. 2026AFA066), and the Fundamental Research Funds for the Central Universities (Grant No. 2042026kf0051). The numerical calculations in this paper have been done in part on the supercomputing system in the Supercomputing Center of Wuhan University.

\bibliography{refs}

\clearpage
\appendix
\setcounter{table}{0}
\setcounter{figure}{0}
\setcounter{equation}{0}
\renewcommand{\thetable}{S\arabic{table}}
\renewcommand{\thefigure}{S\arabic{figure}}
\renewcommand{\theequation}{S\arabic{equation}}

\twocolumn[
\begin{center}
    {\LARGE\bfseries Supplementary Material\par}
    \vspace{1.2em}
\end{center}
]

\begin{figure}[!t]
    \centering
    \includegraphics[width=0.85\linewidth]{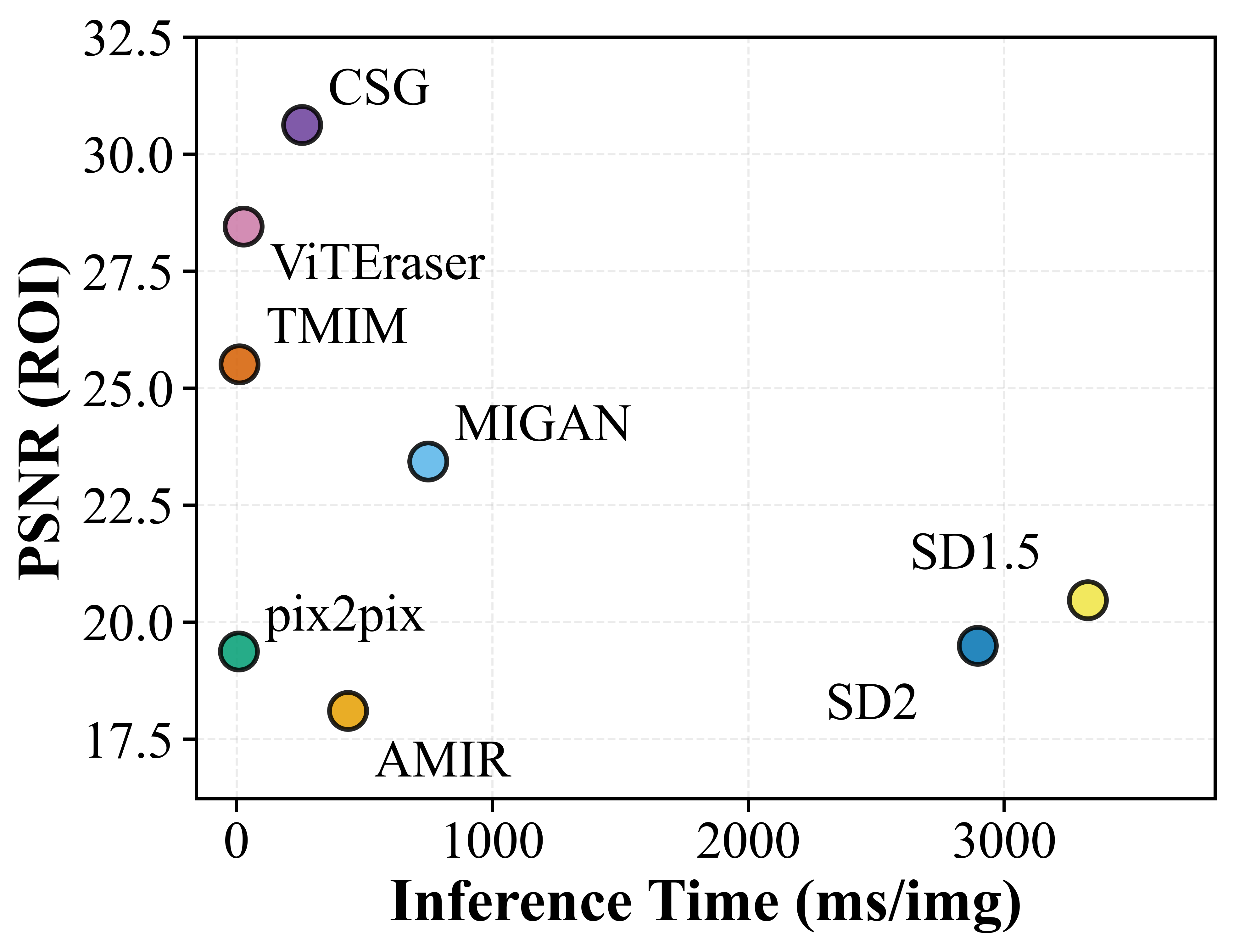}
    \caption{Efficiency--fidelity trade-off. Each point represents one method;
        the $x$-axis shows inference time (ms/img, batch size 1) and the
        $y$-axis shows PSNR$_\mathrm{ROI}$. CSG achieves the best restoration
        quality with competitive inference speed.}
    \label{fig:efficiency_tradeoff}
\end{figure}


\section{Notation}
\label{sec:notation}

Table~\ref{tab:notation} summarizes the mathematical symbols used throughout
the main paper and this supplementary material.

\begin{table*}[!htb]
    \centering
    \small
    \begin{tabular}{@{}cl@{\hspace{1.8em}}cl@{}}
        \toprule
        Symbol                                                                & Description                                         & Symbol & Description \\
        \midrule
        \multicolumn{4}{@{}l}{\textit{Images and pixel domain}}                                                                                            \\[2pt]
        $\mathbf{x}^m$                                                        & marked image                                        &
        $\mathbf{x}^c$                                                        & clean image                                                                \\
        $\hat{\mathbf{x}}^c$                                                  & predicted clean image                               &
        $H,W,C$                                                               & height, width, channels                                                    \\
        $B$                                                                   & batch size                                          &
        $n$                                                                   & number of test pairs (1{,}000)                                             \\
        $u$                                                                   & pixel-space coordinate                              &
        $\mathbf{p}$                                                          & pixel-level annotation probability map                                     \\
        $\Delta$                                                              & per-pixel difference map                            &
        $\mathbf{1}[\cdot]$                                                   & indicator function                                                         \\
        $\mathbf{y}(u)$                                                       & region-aware pixel target                           &
        $\hat{\mathbf{x}}^g,\hat{\mathbf{x}}^f$                               & pixel predictions from gated / fully-noised latent                         \\
        \midrule
        \multicolumn{4}{@{}l}{\textit{Encoder, decoder, and latent space}}                                                                                 \\[2pt]
        $E$                                                                   & domain-adapted MAE encoder                          &
        $D$                                                                   & fine-tuned RAE decoder                                                     \\
        $\mathbf{W}\in\mathbb{R}^{d\times d'}$                                & linear projection matrix                            &
        $N$                                                                   & number of spatial tokens                                                   \\
        $d$                                                                   & encoder token dimension (768)                       &
        $d'$                                                                  & compact latent dimension (384)                                             \\
        $\mathbf{z}^h$                                                        & high-dim.\ token features ($N{\times}d$)            &
        $\mathbf{z}^\ell$                                                     & compact latent, $\mathbf{z}^h\mathbf{W}$                                   \\
        $\mathbf{z}^{h,m}$                                                    & marked-image high-dim.\ token features              &
        $\mathbf{z}^{\ell,m}$                                                 & marked compact latent, $\mathbf{z}^{h,m}\mathbf{W}$                        \\
        $\widetilde{\mathbf{z}}^h$                                            & lifted latent, $\mathbf{z}^\ell\mathbf{W}^\top$     &
        $\bar{\mathbf{z}}^\ell$                                               & channel-normalized compact latent                                          \\
        $\operatorname{Norm}(\cdot)$                                          & channel-wise normalization                          & & \\
        $\bar{\mathbf{z}}^{\mathrm{noisy}}$                                   & noise-injected normalized latent                    &
        $\mathbf{z}^{\mathrm{blend}}$                                         & decoder-space blended latent                                               \\
        $\mathbf{z}^{\mathrm{denoised}}$                                      & lifted denoised latent (decoder space)              &
        $\mathbf{m}_{\mathrm{dec}}$                                           & binary blend mask on $\mathcal{T}\cup\mathcal{C}$                          \\
        \midrule
        \multicolumn{4}{@{}l}{\textit{Segmentation head and token selection}}                                                                              \\[2pt]
        $S$                                                                   & lightweight segmentation head                       &
        $\mathbf{q}_{\mathrm{seg}}$                                           & segmentation query vector                                                  \\
        $S_{\mathrm{proj}}$                                                   & MLP for query projection                            &
        $S_{\mathrm{dec}}$                                                    & query-conditioned decoder                                                  \\
        $\Phi(\cdot)$                                                         & multi-scale feature readout                         &
        $\Omega_i$                                                            & image region for token $i$                                                 \\
        $\mathbf{c}$                                                          & class token (CLS)                                   &
        $s_i$                                                                 & annotation score of token $i$                                              \\
        $\theta_s$                                                            & segmentation score threshold                        &
        $\mathcal{T}_{\mathrm{seg}}$                                          & tokens selected by segmentation                                            \\
        $\mathcal{T}$                                                         & final target token set                              &
        $\mathcal{C}$                                                         & latent context region                                                      \\
        $r$                                                                   & dilation radius (token level)                       &
        $r_h$                                                                 & context dilation radius (training)                                         \\
        $\mathrm{dil}(\cdot,r)$                                               & morphological dilation, radius $r$                  &
                                                                              &                                                                            \\
        \midrule
        \multicolumn{4}{@{}l}{\textit{Channel Gate and noise injection}}                                                                                   \\[2pt]
        $\Gamma_h,\Gamma_l$                                                   & high-/low-dim.\ gate networks                       &
        $\mathbf{c}_h\in\mathbb{R}^{d},\mathbf{c}_l\in\mathbb{R}^{d'}$        & conditioning embeddings for gate networks                                  \\
        $\mathbf{z}^m$                                                        & marked latent                                       &
        $\bar{\mathbf{z}}^{\ell,m}$                                           & channel-normalized marked latent                                           \\
        $\mathbf{g}_i\in[0,1]^{d'}$                                           & channel gate for token $i$                          & & \\
        $g_{i,c}$                                                             & gate value at token $i$, channel $c$                &
        $\bar{g}_i$                                                           & mean gate, $d'^{-1}\!\sum_c g_{i,c}$                                       \\
        $\theta_g$                                                            & gate-mean threshold                                 &
        $\boldsymbol{\epsilon}_i\sim\mathcal{N}(\mathbf{0},\mathbf{I})$       & sampled noise                                                              \\
        $\tau,\tau_{\mathrm{dec}}$                                            & gate threshold; decoder noise                       &
        $\sigma$                                                              & noise scale                                                                \\
        $\eta$                                                                & background gate-value penalty coefficient           &
        $T$                                                                   & gate activation temperature                                                \\
        $t_{\mathrm{shift}}$                                                  & noise injection time step                           &
        $t_0,t_k,t_K$                                                         & DDT trajectory time steps                                                  \\
        $\tilde{t}$                                                           & time-shifted noise scale                            &
        $s$                                                                   & time-shift scaling factor                                                  \\
        $g_{\min}$                                                            & gate lower bound (ablation)                         &
        $\mathbf{d}_\theta$                                                   & DDT denoiser velocity output                                               \\
        \midrule
        \multicolumn{4}{@{}l}{\textit{Pixel-domain regions}}                                                                                               \\[2pt]
        $\mathcal{M}$                                                         & annotation region                                   &
        $\mathcal{R}$                                                         & transition ring region                                                     \\
        $\mathcal{B}$                                                         & background region                                   &
        $\mathcal{M}_h,\mathcal{C}_h$                                         & token-level annotation / context set                                       \\
        $\lambda_\mathcal{M},\lambda_\mathcal{R},\lambda_\mathcal{B}$         & region loss weights                                 &
        $\rho$                                                                & transition-region weight factor                                            \\
        $\Omega$                                                              & full image domain                                   &
        $\mathcal{B}_{\mathrm{bg}}$                                           & background region (evaluation)                                             \\
        $\mathcal{R}_{8}$                                                     & 8-pixel evaluation ring                             & & \\
        \midrule
        \multicolumn{4}{@{}l}{\textit{Loss functions}}                                                                                                     \\[2pt]
        $\mathcal{L}_{\mathrm{proj}}$                                         & projector reconstruction loss                       &
        $\mathcal{L}_{\mathrm{seg}}$                                          & segmentation head loss                                                     \\
        $\mathcal{L}_{\mathrm{CG}}$                                           & Channel Gate pixel loss                             &
        $\mathcal{L}_{\mathrm{aux}}$                                          & Channel Gate auxiliary loss                                                \\
        $\mathcal{L}_{\mathrm{DDT}}$                                          & sparse DDT denoising loss                           &
        $\mathcal{L}_{\mathrm{GRKD}}$                                         & guided relational knowledge distillation loss                              \\
        $\lambda_{\mathrm{lat}},\lambda_{\mathrm{bg}},\lambda_{\mathrm{rec}}$ & Channel Gate auxiliary loss weights                 &
        $w_{\mathcal{M}},w_{\mathcal{R}},w_{\mathrm{REPA}},w_{\mathrm{flow}}$ & sparse DDT objective weights                                               \\
        \bottomrule
    \end{tabular}
    \caption{Summary of notation used in the main paper and supplementary material.}
    \label{tab:notation}
\end{table*}


\section{Implementation Details}

\subsection{Dataset Construction}

The real clinical ultrasound dataset consists of 25,594 / 400 / 1,000
train/validation/test clean--marked image pairs from GE, Philips, Mindray, and
Siemens ultrasound systems, as stated in the main paper. Here we provide
additional details on data acquisition, pair construction, and data governance.

\begin{figure*}[!htb]
    \centering
    \includegraphics[width=0.95\linewidth]{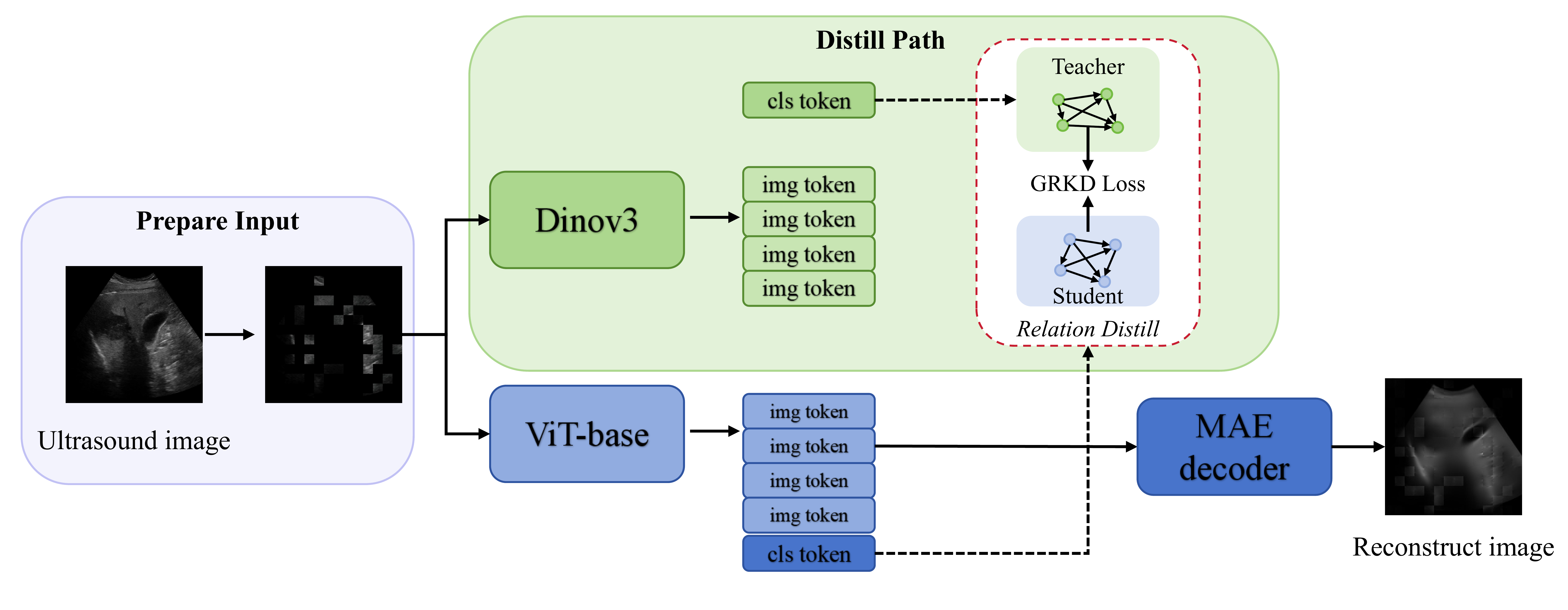}
    \caption{First-stage domain adaptation pipeline. We distill DINOv3~\citep{simeoni2025dinov3} knowledge into MAE
        through guided relational knowledge distillation (GRKD), aligning global
        CLS-token and token-level structural relationships while adapting to
        ultrasound domain characteristics.}
    \label{fig:supplementary}
\end{figure*}

\textbf{Paired data acquisition.} Each pair corresponds to the same ultrasound
examination frame exported from the ultrasound system at two annotation states:
before and after the system rendered real machine-generated clinical
measurement annotations. The marked images contain genuine device-generated
annotations, including electronic crosshair calipers, linear measurement
guides, textual dimension annotations, and elliptical or circular measurement
contours. Clean images are not produced by manually erasing annotations, and
marked images are not created by synthetically overlaying them.

\textbf{Pair construction and quality control.} Candidate pairs are
formed by sorting exported files lexicographically and grouping consecutive
entries into adjacent pairs (verifying identical image dimensions), since
filenames do not explicitly encode clean--marked pairings. To identify which
image in each pair is annotated, both images are checked against a manually
curated reference list of marked frames: if exactly one image of the pair
appears in the reference list, it is assigned as the marked frame and the
remaining image as the clean frame. Pairs in which both or neither image appear
in the reference list are skipped for manual review and excluded unless
verified. This procedure preserves the one-to-one correspondence between clean
and marked exports of the same examination frame.

\textbf{Organ and clinical categories.} The dataset covers representative
clinical categories, including abdominal organs (e.g., liver, gallbladder,
pancreas, spleen, kidney, and bladder), obstetric scans (early-pregnancy and
mid/late-pregnancy fetal views), gynecologic scans (e.g., uterus),
superficial-organ scans, and male urologic scans (e.g., prostate and testis).

\textbf{Motivation for using real clinical annotations.} The CT, MRI, and
X-ray experiments rely on synthetic annotations generated under a controlled
protocol, whose geometric and textural diversity is necessarily limited
compared with genuine device-rendered clinical annotations (electronic
calipers, measurement guides, and textual dimensions), which vary across
organs, operators, and scanner configurations. The real ultrasound dataset
therefore complements the public datasets by evaluating restoration quality
under authentic clinical annotation conditions.

\textbf{Synthetic annotation protocol and real--synthetic comparison.} For the
public CT, MRI, and X-ray datasets, synthetic annotations are rendered on top
of clean 2D slices under a unified protocol designed to mimic clinical
measurement overlays while recording an exact pixel-level annotation mask.
Specifically: (i)~\emph{Placement and geometry}: when an organ or lesion
reference mask is available, dashed measurement calipers with crosshair
(\(+\)) or diagonal (\(\times\)) endpoints are placed along the principal
(long) axis of the masked structure, and clinical text tags are placed adjacent
to the region; otherwise, annotations are sampled within the central image
area. Linear measurement tools and text labels are enabled independently with
probabilities 0.7 and 0.4, respectively; if neither is triggered, one overlay
is forcibly added so that every image contains at least one annotation.
(ii)~\emph{Typography, stroke, and color}: stroke width (1--2\,px at 512\,px
reference scale; 80\% / 20\%), dash spacing (4--8\,px), cursor half-size
(4--6\,px), and sans-serif font scale (0.4--0.6) scale proportionally with
\(\min(H, W) / 512\). We sample a single base color for all overlays in each
image from six clinical hues (yellow, cyan, orange, green, white, blue), apply
random per-channel jitter in \([-20, 20]\), and alpha-blend the overlays onto
the clean image with opacity \(\alpha \in [0.7, 1.0]\). We sample measurement
values from 0.5 to 15.0 and randomly pair them with a unit string drawn from
\(\{\text{mm}, \text{cm}, \text{``''}\}\) (with ``mm'' selected at 0.5
probability and ``cm'' or unitless at 0.25 each), while text labels are drawn
from a fixed vocabulary of common anatomical and view terms.

\begin{figure*}[!htb]
    \centering
    \includegraphics[width=0.98\textwidth]{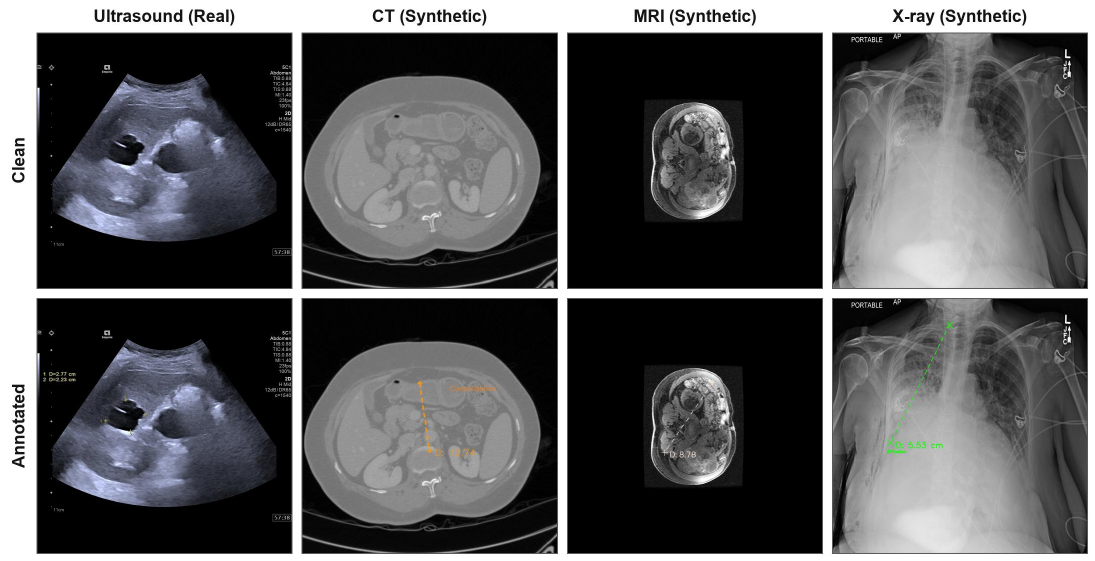}
    \caption{Qualitative comparison between real device-rendered clinical
        ultrasound annotations (left) and controlled synthetic annotations on
        CT, MRI, and X-ray test images (right). Top: clean images; bottom:
        corresponding annotated images.}
    \label{fig:real_vs_syn}
\end{figure*}

Figure~\ref{fig:real_vs_syn} shows representative clean--annotated pairs from
real clinical ultrasound alongside synthetic CT, MRI, and X-ray test examples.
Visually, synthetic overlays exhibit sharper anti-aliased strokes and more
regular font rendering, whereas real clinical annotations feature diverse
vendor-specific fonts, subtle compression blending, and complex multi-caliper
layouts. In terms of text generation, synthetic labels are sampled independently
of exact anatomical semantics, unlike authentic clinical measurement captions.

\textbf{Data partitioning and governance.} Although medical image de-annotation
is formulated as localized single-image restoration and the synthetic
annotations for CT, MRI, and X-ray are rendered independently at the 2D
image-pair level (with each clean--marked pair kept in the same split), we
partition all CT and MRI datasets strictly at the case, volume, or subject
level to prevent patient or case overlap across splits: CHAOS CT is split by case
(14 / 6 / 20 train / validation / test cases; 2,078 / 796 / 3,532 slices),
COVID19-CT by volume (13 / 4 / 3 volumes; 1,185 / 637 / 650 slices, with zero
case overlap with the test split), LiverTumorSeg by volume (36 / 7 / 8 volumes;
8,042 / 494 / 719 slices), and TotalSegmentator MRI by subject following its
official metadata split (449 / 112 / 55 subjects; 11,731 / 3,003 / 1,640
slices). For SIIM-ACR X-ray, we retain the official test split and partition
the official training split into disjoint train and validation subsets
(9,347 / 1,328 / 1,372 images). Together, these splits yield the 32,383 / 6,258
multimodal training and validation pairs reported in the main paper, with the
3,000-pair multimodal test set sampled from the disjoint 7,913-pair test pool.

For the clinical ultrasound cohort, because patient identifiers were removed
during de-identification, a strict patient-level split cannot be reconstructed.
We therefore split at the pair level, ensuring that the clean and marked
versions of each frame always remain in the same split, and use device-balanced
validation and test subsets to reduce scanner-related sampling bias. The
remaining pairs are used for training. The clinical data were de-identified
before use and processed under institutional ethics approval.

\subsection{Annotation Mask Extraction}
\label{sec:mask_extraction}

Pixel-level annotation masks are used both to supervise the segmentation head
and Channel Gate during training and to evaluate restoration quality in the
annotation region (PSNR$_{\mathrm{ROI}}$, SSIM$_{\mathrm{ROI}}$).
Because the clean--marked pairs are acquired from the ultrasound device
without manual pixel labelling, we derive these masks automatically from
each paired frame, providing low-cost training supervision as well as
evaluation masks via the following four-step pipeline.

\textbf{Step 1: pixel-wise absolute difference.}
For each pixel position, we compute the per-channel absolute difference between
the marked frame $\mathbf{x}^m$ and the clean frame $\mathbf{x}^c$, then
take the maximum across the three color channels:
\begin{equation}
    \Delta(i,j) = \max_{c} \bigl|\mathbf{x}^m_{c}(i,j) - \mathbf{x}^c_{c}(i,j)\bigr|.
\end{equation}

\textbf{Step 2: binary thresholding.}
A binary raw mask is obtained by thresholding $\Delta$ at value 15 (on the 0--255
scale) to suppress JPEG compression artifacts and sensor noise:
\begin{equation}
    M_{\mathrm{raw}}(i,j) = \mathbf{1}\bigl[\Delta(i,j) > 15\bigr].
\end{equation}

\textbf{Step 3: morphological dilation.}
Ultrasound measurement annotations (e.g.\ electronic calipers and dotted guide
lines) are rendered as dashed strokes with sub-pixel or single-pixel gaps
between dashes.
To bridge these narrow gaps while preserving the dashed character of the marks,
we dilate $M_{\mathrm{raw}}$ with a $3\times3$ rectangular structuring element
(one iteration), leaving gaps larger than two pixels intact.

\textbf{Step 4: connected-component filtering.}
We next apply 8-connected-component filtering to the dilated mask and retain
components with area strictly greater than 8 pixels. Because an interior
isolated pixel expands to a full $3\times3$ patch ($9\,\mathrm{px}$) after
dilation, this step retains complete $3\times3$ dilated components while
discarding incomplete components clipped along image borders (area $\le 8\,\mathrm{px}$).

The resulting masks are generated offline and used for both training
supervision and ROI-based evaluation.

\subsection{Training Protocol Overview}

CSG is trained in stages. We first adapt the MAE encoder~\citep{he2022masked} to medical images.
With the encoder fixed, we then fine-tune the RAE decoder and learn the latent
projector through representation reconstruction. We next train the segmentation
head with the encoder fixed, train the Channel Gate with the encoder, projector,
segmentation head, and pixel-space decoder fixed, and finally train the sparse DDT with all preceding
modules fixed. Unless otherwise stated, all DDT ablation results reported in
this supplement are taken from the 40-epoch checkpoint, using the same paired
train/validation split and evaluation protocol. The latent dimensions are
fixed to \(d=768\) and \(d'=384\).

Experiments were conducted on a Linux server running Ubuntu
22.04.5 LTS. GPU experiments used NVIDIA GeForce RTX 5090 GPUs
with 32 GB of memory per GPU. The main software
environment used Python 3.11.13, PyTorch 2.8.0+cu128, and CUDA
12.8. The compute node was equipped with Intel Xeon Gold 6230
CPUs and 125 GiB of system memory. Training experiments used a
fixed random seed of 42; inference evaluations use fixed deterministic seeds
within each benchmark, and repeated-seed stability is averaged over five
independent random seeds.

\subsection{Computational-Cost Measurement}

We report DDT GFLOPs per denoising step, full-model FLOPs per denoising
trajectory, batch-size-one peak GPU memory, and inference throughput. The
efficiency plot reports batch-size-one inference latency, whereas throughput is
measured separately at batch size 8. DDT
GFLOPs count the operations performed by the DDT forward pass. Full-model
FLOPs include one encoder pass, 50 DDT denoising steps, and one decoder pass
(the encoder is run once per image rather than once per denoising step),
and are measured on the 196-token profiling configuration (59 target and 137
context tokens). Because our
step-count sweep (Table~\ref{tab:steps_context}) shows negligible quality
change between 20 and 50 steps, subsequent image evaluations in this
supplement use 20 denoising steps by default unless otherwise noted. Peak memory
is measured by running 100
steps at batch size 1 and recording the maximum single-GPU memory usage
observed across the two GPUs during that run. These
definitions are used for all variants in the efficiency comparison.

\textbf{Selected-token fraction across modalities.} Because sparse DDT cost
scales with the number of retained tokens, Table~\ref{tab:token_fraction}
reports the average fraction of selected spatial tokens out of the
\(64 \times 64 = 4{,}096\) latent grid across the ultrasound test set and the
disjoint multimodal test pool. Across all four modalities, the final sparse
support \(\mathcal{T}\cup\mathcal{C}\) (\(r = 1\)) accounts for only
1.59\%--3.46\% of spatial tokens on average (65.2--141.6 tokens). The
196-token profiling configuration (4.79\%) used in Table~4 of the main paper
exceeds the mean selected-token count for each modality.

\begin{table}[!htb]
    \centering
    \footnotesize
    \setlength{\tabcolsep}{1.6pt}
    \begin{tabular}{@{}lrrrr@{}}
        \toprule
        Modality & \(N\) & Target \(\mathcal{T}\) & Context \(\mathcal{C}\) & Union \(\mathcal{T}\cup\mathcal{C}\) \\
        \midrule
        Ultrasound & 1,000 & 61.14 (1.49\%) & 80.42 (1.96\%) & 141.56 (3.46\%) \\
        CT         & 4,901 & 22.45 (0.55\%) & 42.76 (1.04\%) &  65.21 (1.59\%) \\
        MRI        & 1,640 & 23.04 (0.56\%) & 45.49 (1.11\%) &  68.53 (1.67\%) \\
        X-ray      & 1,372 & 23.19 (0.57\%) & 45.83 (1.12\%) &  69.02 (1.69\%) \\
        \bottomrule
    \end{tabular}
    \caption{Mean number and percentage of selected spatial latent tokens (out
        of \(64 \times 64 = 4{,}096\) tokens, \(r = 1\)) across the ultrasound
        test set and the disjoint multimodal test pool.}
    \label{tab:token_fraction}
\end{table}


\section{Training Details}

\subsection{Domain Adaptation Details}

We adapt the MAE encoder to medical ultrasound images through a two-stage
process combining masked autoencoding and knowledge distillation from a
pretrained DINOv3-Large~\citep{simeoni2025dinov3} teacher. This adaptation is motivated by the
representation-level comparison in Table~5 of the main paper: under the
matched decoder-training protocol, a generic DINOv2 encoder achieves 27.15 dB
PSNR on ultrasound reconstruction, compared to 42.90 dB for our
domain-adapted MAE. This controlled comparison indicates that the generic
DINOv2 representation is less suitable for this ultrasound reconstruction
setting and motivates medical-domain adaptation.

\textbf{Encoder adaptation.} We first adapt the encoder using masked
autoencoding and guided relational knowledge distillation (GRKD) from a pretrained
DINOv3-Large~\citep{simeoni2025dinov3} teacher, followed by task-specific
fine-tuning on paired clean/marked ultrasound data. All encoder domain
adaptation is conducted exclusively on the training split; validation and test
images are never used during adaptation. The adapted encoder is
then frozen for all downstream CSG stages. The first-stage distillation
procedure is illustrated in Figure~\ref{fig:supplementary}.

\textbf{RAE decoder and projector training.} With the encoder frozen, we
jointly train the RAE decoder \(D\) and the linear projector \(\mathbf{W}\)
that maps high-dimensional encoder tokens (\(d=768\)) to the compact latent
space (\(d'=384\)). The training objective combines pixel-space reconstruction
loss, perceptual loss (LPIPS, weight 0.1), and adversarial loss with an
adaptively scaled weight, following the RAE~\citep{zheng2025rae} recipe. The projector is
supervised by an auxiliary representation reconstruction constraint
\(    \mathcal{L}_{\text{proj}} = \|(\mathbf{z}^h\mathbf{W})\mathbf{W}^{\top} - \mathbf{z}^h\|_2^2\)
to preserve encoder feature fidelity. We train for up to 50 epochs with batch size
6, learning rate \(1 \times 10^{-4}\), AdamW optimizer (weight decay 0,
gradient clipping at 1.0), and bf16 mixed precision (the discriminator uses
fp32). Model selection and early stopping (patience 15 epochs) are based on
marked-image SSIM on the validation set.

\textbf{Encoder feature aggregation.} We optionally average the token features
from the last four encoder blocks (layers 8--11) before projection, following
the RAEv2 multi-layer aggregation strategy. The main paper (Table~5) reports the
resulting reconstruction quality comparison; the two variants perform
comparably, so we adopt the simpler single-layer representation in all main
experiments.

\textbf{Data augmentation.} Following the same paired clean/marked sampling
as encoder adaptation, we apply horizontal flip (p=0.5), random crop (p=0.35,
min scale 0.9), rotation (\(\pm 8^\circ\)), brightness/contrast jitter (0.08),
per-channel color jitter (0.05), and Gaussian blur (p=0.1, radius 0.6),
identically to the clean and marked images in a pair to preserve pixel
alignment.

\textbf{Latent noise robustification.} Because the decoder is later called on
noise-injected latents produced by the Channel Gate and sparse DDT (main
paper, ``Adaptive Noise Gating''), we expose it to synthetic latent noise during training:
each projected latent is perturbed by adding isotropic Gaussian noise
\(\sigma \boldsymbol{\epsilon}\) (\(\boldsymbol{\epsilon} \sim \mathcal{N}(\mathbf{0}, \mathbf{I})\))
whose per-sample standard deviation is drawn from a half-normal distribution,
\(\sigma \sim |\mathcal{N}(0, \tau_{\mathrm{dec}}^2)|\) with
\(\tau_{\mathrm{dec}} = 0.6\), before decoding, while validation
uses \(\tau_{\mathrm{dec}} = 0\) (clean latents) to track undistorted reconstruction
quality. This is intended to reduce the train-test distribution mismatch
between clean projected latents and the noisy latents encountered downstream.

\textbf{Adversarial training.} We use a DINO ViT-Small/8 discriminator
operating at \(224\times224\) resolution. Using 0-indexed epochs, we apply a
five-epoch warm-up (epochs 0--4) and enable the discriminator from epoch 5
onward (both the generator's adversarial loss and the discriminator's own
updates start at epoch 5), with discriminator learning rate \(5\times10^{-5}\),
a base adversarial scaling factor of 0.1 multiplying the gradient-norm-based
adaptive weight, and gradient clipping at 1.0. This warm-up allows
the reconstruction and perceptual losses to establish an initial decoder
solution before the adversarial signal is introduced.

\subsection{Latent Statistics Computation}

After decoder and projector training, we compute normalization statistics for the
projected latent space to stabilize downstream Channel Gate and DDT training.
We pass the entire training set across all four ultrasound vendor subsets (GE,
Philips, Mindray, and Siemens) through the frozen encoder and trained projector, collecting the projected latent tokens
\(\mathbf{z}^\ell \in \mathbb{R}^{N \times d'}\) from both clean and marked images.
The test set is never used in this computation.
For each latent, we compute the normalization statistics, which the training
code loads and applies in float32 precision:
\emph{(i)}~scalar mean, variance, and standard deviation over all
\(B \times N \times d'\) elements;
\emph{(ii)}~per-channel mean, variance, and standard deviation (averaging over
spatial positions and samples);
\emph{(iii)}~per-spatial-location mean, variance, and standard deviation
(averaging over channels and samples).
Although all three sets of statistics are saved, Channel Gate and DDT training
use the per-channel mean and standard deviation for latent normalization
(matching Eq.~\ref{eq:norm} of the main paper).

\subsection{Segmentation Head Training}
\label{sec:seg_head}

The segmentation head is trained independently to predict annotation masks from
encoder features. We use a lightweight architecture that operates on both patch
and pixel levels for accurate localization.

\textbf{Architecture.}
The segmentation head reads features from the last \(L_s=4\) encoder blocks and
produces annotation-probability maps through a three-stage hierarchical decoder,
all operating on the frozen backbone's intermediate outputs.

\emph{Hierarchical feature extraction.}
From the last \(L_s=4\) saved encoder blocks (0-indexed layers 8--11), three
intermediate states are tapped for the three readout stages: layer~8 for
\emph{quarter}, layer~10 for \emph{half}, and layer~11 for \emph{full}.
At each stage a lightweight patch-token adapter---a residual bottleneck
(768\,$\to$\,128\,$\to$\,768) with zero-initialized output projection---adapts
the patch tokens without modifying backbone activations.
The adapted tokens are reshaped to the patch grid and passed through a feature
projector (1\(\times\)1 conv \(\to\) GroupNorm \(\to\) GELU \(\to\)
3\(\times\)3 conv \(\to\) GroupNorm \(\to\) GELU) that maps
\(d=768\) channels to \(d_f=256\).

\emph{Progressive upsampling.}
Each projected feature map is upsampled with a stack of transposed-convolution
blocks (ConvTranspose2d \(\to\) GroupNorm \(\to\) GELU \(\to\) 3\(\times\)3
conv \(\to\) GroupNorm \(\to\) GELU, each doubling the spatial resolution and
halving the channel count down to a minimum base width \(d_b\)):
the quarter stage applies 2 upsample steps (producing \(H/4\) maps),
the half stage 3 steps (\(H/2\) maps),
and the full stage 4 steps (full-resolution \(H\) maps).

\emph{CBAM spatial attention.}
After upsampling, each stage applies a CBAM-style attention module: channel
attention (global average pool \(\to\) two-layer MLP with squeeze ratio 4,
floored at a minimum hidden width of 8, \(\to\) sigmoid gate) followed by
spatial attention (7\(\times\)7
conv on the concatenation of channel-wise average and maximum pools \(\to\)
sigmoid gate).

\emph{Cascade context fusion.}
The half stage concatenates its upsampled feature map with the bilinearly
upsampled quarter logits and their sigmoid, then fuses them with a
feature projector; the full stage performs the same operation using
half-stage logits.
This coarse-to-fine cascade lets each stage refine the previous stage's
boundary estimate before generating its own prediction.

\emph{Dynamic mask prediction.}
Each stage predicts a segmentation logit map via a hyper-network conditioned
on the per-image CLS token (processed through a LayerNorm + two-layer MLP
adapter).
A \emph{hyper-MLP} maps the CLS token to a dynamic filter
\(\mathbf{w}_{\text{dyn}} \in \mathbb{R}^{d_{\text{stage}}}\),
and a \emph{hyper-bias} MLP produces a scalar offset \(b_{\text{dyn}}\).
The logit at each spatial location \((h,w)\) is then:
\begin{equation}
    \ell(h,w) = \langle \mathbf{f}(h,w),\,\mathbf{w}_{\text{dyn}} \rangle + b_{\text{dyn}},
\end{equation}
where \(\mathbf{f}(h,w)\) is the post-attention feature vector.
All three stages produce logit maps at their native resolutions; the loss at
each stage is computed at that stage's resolution with the annotation mask
resized to match. The full-stage logit map is used as
the primary segmentation prediction, and the full-stage query token (derived
from the CLS token) is also exported as the segmentation query
\(\mathbf{q}_{\mathrm{seg}}\) for downstream DDT conditioning.

\textbf{Training objective.}
Each of the three stages is supervised with a combination of binary
cross-entropy and Dice loss. For annotated images, the multi-stage loss is:
\begin{equation}
    \begin{aligned}
        \mathcal{L}_{\text{seg}} = {} & \sum_{s \in \{\text{quarter}, \text{half}, \text{full}\}}
        w_s \Big( w_{\text{BCE}} \mathcal{L}_{\text{BCE}}^s(\text{logits}_s, \text{mask})                                  \\
                                      & + w_{\text{Dice}} \mathcal{L}_{\text{Dice}}^s(\text{logits}_s, \text{mask}) \Big),
    \end{aligned}
\end{equation}
where \(w_{\text{quarter}} = 0.15\), \(w_{\text{half}} = 0.3\),
\(w_{\text{full}} = 1.0\), \(w_{\text{BCE}} = 1.0\), and
\(w_{\text{Dice}} = 1.0\).
The BCE loss uses a positive class weight of 5.0 to handle the class imbalance
between annotation and background pixels.
We additionally apply a regularization term
\(w_{\text{clean}} \mathcal{L}_{\text{BCE}}(\text{logits}_s,
\mathbf{0})\) with \(w_{\text{clean}} = 0.25\) at all three stage resolutions
on clean images (images without
annotations) to suppress false positives.
\textbf{Training settings.} We train for 50 epochs with batch size 4 on a single
GPU, learning rate \(2 \times 10^{-4}\) with cosine annealing to 0 (no warmup),
and AdamW optimizer (betas \((0.9, 0.999)\), weight decay 0, gradient clipping
at 1.0). We use fp16 mixed precision, gradient accumulation steps 1, and random
seed 42. Early stopping monitors validation IoU with patience 20 epochs and
delta \(10^{-4}\). The input resolution is \(1024 \times 1024\) with patch size
16. Data augmentation includes horizontal flip (p=0.5), random crop (p=0.5,
min scale 0.9), rotation (\(\pm 8^\circ\)), brightness/contrast jitter
(0.12), blur (p=0.15, radius 0.8), and Gaussian noise (\(\sigma = 0.02\)). The encoder
remains frozen during segmentation head training.

\subsection{Channel Gate Training Details}

\subsubsection{Complete Objective Function}

The standalone Channel Gate is trained separately from the sparse DDT. Its
full objective augments the region-weighted pixel-space loss
\(\mathcal{L}_{\mathrm{CG}}\) (Eq.~\ref{eq:lcg} of the main paper) with
auxiliary latent and gate regularizers \(\mathcal{L}_{\mathrm{aux}}\):
\begin{equation}
    \mathcal{L}_{\mathrm{CG}}^{\mathrm{total}}
    = \mathcal{L}_{\mathrm{CG}} + \mathcal{L}_{\mathrm{aux}},
\end{equation}
where \(\mathcal{L}_{\mathrm{CG}} = \lambda_{\mathcal{M}}\mathcal{L}_{\mathcal{M}}
+ \lambda_{\mathcal{R}}\mathcal{L}_{\mathcal{R}}
+ \lambda_{\mathcal{B}}\mathcal{L}_{\mathcal{B}}\) combines the
marked-region, transition-ring, and background pixel-space losses, and the
auxiliary regularizer is defined as
\begin{equation}
    \begin{aligned}
        \mathcal{L}_{\text{aux}} = {} & \lambda_{\text{lat}}
        \mathbb{E}_{i \in \mathcal{B}_{\text{tok}}, c}
        \left[ |\bar{\mathbf{z}}^{\text{noisy}}_{i,c} - \bar{\mathbf{z}}^{\ell,m}_{i,c}| \right]           \\
                                      & + \lambda_{\text{bg}} \mathbb{E}_{i \in \mathcal{B}_{\text{tok}}}
        \left[ \phi_T(a_i)^2 + \eta a_i^2 \right]                                                          \\
                                      & + \lambda_{\text{rec}} \mathbb{E}_{i \in \mathcal{M}_{\text{tok}}}
        \left[ \max(\tau - a_i, 0)^2 \right],
    \end{aligned}
\end{equation}
where \(a_i = \max_c g_{i,c}\) is the strongest channel gate at token \(i\),
\(\phi_T(a) = \text{sigmoid}((a - \tau)/T)\) is a soft gate activation,
\(\mathcal{M}_{\text{tok}}\) and \(\mathcal{B}_{\text{tok}}\) are marked and
background token sets, \(\mathbb{E}\) denotes averaging, and \(\eta\) is the
background gate-value penalty coefficient. These terms
encourage background latents to remain unchanged, background gates to stay
near zero, and marked-region gates to exceed threshold \(\tau\). For the
Channel Gate checkpoint used in the main experiments, the active weights are
\(\lambda_{\mathcal{M}}=1.0\), \(\lambda_{\mathcal{R}}=1.0\),
\(\lambda_{\mathcal{B}}=1.0\), \(\lambda_{\text{lat}}=1.0\),
\(\lambda_{\text{bg}}=0.1\), and \(\lambda_{\text{rec}}=1.0\).
We use \(\tau=0.5\), gate activation
temperature \(T=0.1\), and background gate-value penalty coefficient
\(\eta=0.1\).

\subsubsection{Mask Construction and Training Settings}

\textbf{Mask construction.} The marked, transition-ring, and background
regions are constructed consistently with the region definitions in the main
paper. The ring is obtained by dilating the marked region by two pixels and
subtracting the original region; the complement of the dilated region defines
the background. At the latent token level, the same pixel-level dilation is
projected onto the token grid via patchification.

\textbf{Training settings.} We train for up to 50 epochs with batch size 4 on a
single GPU, learning rate \(2 \times 10^{-4}\), and cosine annealing to 0.
We use the AdamW optimizer (betas \((0.9, 0.999)\),
weight decay 0, gradient clipping at 1.0), gradient accumulation steps 1, and
random seed 42. Mixed precision training is applied. The encoder, projector, segmentation
head, and pixel-space decoder remain frozen during Channel Gate training. The
separate lightweight pixel-space decoder used to supervise the Channel Gate is
pretrained exclusively on the training split using a reconstruction objective
without the denoising loss, so neither validation nor test images are exposed
during its pretraining. The
noise schedule uses \(\sigma = 1.0\) with a fixed time shift.

\subsection{Sparse DDT Training}
\label{sec:sparse_ddt}

The sparse DDT denoiser is trained with all preceding modules (encoder,
projector, segmentation head, Channel Gate, and pixel-space decoder) frozen.
As described in the main paper, the denoiser reconstructs the clean latent
from the gated noisy latent using the annotation-region MSE loss
(Eq.~10 in the main paper) applied to both the marked region \(\mathcal{M}_h\)
and the transition-ring region
\(\mathrm{dil}(\mathcal{M}_h, 2) \setminus \mathcal{M}_h\).

\textbf{Sparsification.}
The original DDT~\citep{wang2025ddt} operates over the full latent grid of
\(N\) tokens.
Because annotation removal is spatially localized, processing all tokens is
wasteful: the vast majority lie in background regions that need no update.
We therefore restrict both the encoder branch and the decoder branch
of the DDT to the selected token subset \(\mathcal{T}\cup\mathcal{C}\),
which covers the annotation region and its dilated context neighborhood.
At inference, the typical selection is \(|\mathcal{T}\cup\mathcal{C}|\ll N\),
yielding a roughly \((N/|\mathcal{T}\cup\mathcal{C}|)^2\) reduction in
self-attention FLOPs (and an \(N/|\mathcal{T}\cup\mathcal{C}|\) reduction in
linear-layer FLOPs) compared with the dense baseline.

\textbf{Decoupled encoder/decoder input.}
In the original DDT both the encoder and decoder branches
receive the same noisy token sequence.
We decouple these two inputs to exploit the side information available in our
task.
Specifically, the \emph{encoder} branch receives the channel-normalized
marked latent \(\bar{\mathbf{z}}^{\ell,m}\), which retains the clean
structure of background and annotation-adjacent tokens.
The \emph{decoder} branch receives the noise-injected latent
\(\bar{\mathbf{z}}^{\mathrm{noisy}}\), the actual trajectory state from
which the velocity is predicted.
This separation gives the encoder a stable, low-noise reference for building
cross-attention keys and values, while the decoder sees the true diffusion
state it must denoise.

\textbf{Additional modulation signals.}
Beyond the standard DDT time and class embeddings, the denoiser receives
two additional conditioning signals.
(1)~\emph{CLS token.}\ The segmentation-query CLS token from the encoder
(dimension \(d\)) is projected to the DDT hidden dimension and added to
the global conditioning vector, providing a compact summary of annotation
content and spatial layout.
(2)~\emph{Channel Gate map.}\ The per-token, per-channel gate values
\(\mathbf{g}_i\) are passed as a spatial conditioning map to the decoder
blocks via a learned scale modulation, allowing the denoiser to modulate
its reconstruction strength according to the gate-predicted annotation
intensity at each token.

\textbf{Training settings.} All DDT ablation values reported in this supplement
use the 40-epoch checkpoint from the corresponding run. We use bf16 mixed
precision, AdamW optimization with zero weight decay, gradient clipping, and
EMA; the learning rate follows the logged schedule from \(1 \times 10^{-4}\)
to \(2 \times 10^{-5}\). During training, the number of denoising steps is
sampled uniformly from 1--3 per batch. Validation uses 4 denoising steps, and
the default image evaluation uses 20 steps. The input sparse context dilation radius \(r_h\) is set to 1 token, defining
the dilated context region
\(\mathcal{C}_h = \mathrm{dil}(\mathcal{M}_h, r_h) \setminus \mathcal{M}_h\);
separately, the transition-ring loss region uses a token-level dilation radius
of 2 (\(\mathrm{dil}(\mathcal{M}_h, 2) \setminus \mathcal{M}_h\)). Data augmentation uses horizontal flip (p=0.5),
random crop (p=0.35, min scale 0.9), rotation (\(\pm 8^\circ\)),
brightness/contrast jitter (0.08), Gaussian blur (p=0.1, radius 0.6), and
Gaussian noise (\(\sigma=0.01\)).

\textbf{DDT objective and denoising schedule.} The sparse DDT objective is
separate from the standalone Channel Gate objective. It combines the
marked-region and transition-ring latent reconstruction losses with optional
REPA and flow losses. In the primary time-shifted configuration, the reported
weights are \(w_{\mathcal{M}}=1.0\), \(w_{\mathcal{R}}=0.5\),
\(w_{\mathrm{REPA}}=0\), and \(w_{\mathrm{flow}}=0\). The REPA ablation uses
\(w_{\mathrm{REPA}}=0.5\). We employ
the Decoupled Diffusion Transformer (DDT) framework with the time schedule of
the selected noise path. The denoiser operates in velocity prediction mode and
integrates the multi-step denoising trajectory to recover the clean latent.


\section{Evaluation Details}

\subsection{Output Compositing Protocol}

To ensure transparent comparison across tables in the main paper and this
supplement, we clarify which evaluations apply pixel-space compositing versus
direct decoder output. For the ultrasound test-set evaluations (main paper
Table~1 and Tables~\ref{tab:background_ring}, \ref{tab:mask_ablation},
\ref{tab:sample_wise}, \ref{tab:seed_stability}, \ref{tab:paired_stats},
and~\ref{tab:case_isolated_us} in this supplement) as well as the
main-checkpoint ultrasound validation sweeps (Table~\ref{tab:steps_context} and
the ultrasound panel of Table~\ref{tab:hparam_sensitivity}), CSG restores the
predicted annotation region and retains unmodified input pixels outside the
predicted restoration region in pixel space. By contrast, the cross-modal
benchmark (main paper Table~2, Table~\ref{tab:multimodal_lpips}, and the X-ray
panel of Table~\ref{tab:hparam_sensitivity}) and the controlled 40-epoch DDT
ablation experiments (main paper Tables~3 and~6, and supplementary ablations
such as Tables~\ref{tab:mm_component_ablation},
\ref{tab:ddt_small_decoder_quality}, \ref{tab:noise_mode}, and~\ref{tab:repa})
evaluate direct RAE decoder outputs without pixel-space compositing, unless
otherwise noted.

\subsection{Background and Transition-Ring Fidelity}

Global reconstruction metrics can obscure unnecessary changes in the preserved
background, while annotation-region metrics do not directly assess the
transition between restored and untouched pixels. We therefore report two
additional diagnostics on the 1,000-pair ultrasound test set. Given the
ground-truth annotation mask (\(\mathcal{M}\)) and the full image domain (\(\Omega\)), the
background region is
\[
    \mathcal{B}_{\mathrm{bg}} = \Omega \setminus \mathcal{M},
\]
and the transition ring is
\[
    \mathcal{R}_{8} = \operatorname{dil}(\mathcal{M}, 8) \setminus \mathcal{M},
\]
where the dilation radius is 8 pixels. Bg-PSNR and Bg-SSIM measure whether a
method introduces unnecessary modifications outside the annotation mask.
Ring-PSNR and Ring-SSIM measure pixel-level agreement and structural
continuity around the restoration boundary, respectively. For PSNR, errors
are accumulated only over the specified region; for SSIM, we average the
full-resolution local SSIM map over the same region. The evaluation ring uses
an 8-pixel radius and is distinct from the 2-pixel ring used for Channel Gate
training in the Channel Gate training section.

\begin{table*}[!htb]
    \centering
    \small
    \begin{tabular}{@{}lrrrr@{}}
        \toprule
        Method       & Bg-PSNR$\uparrow$   & Bg-SSIM$\uparrow$
                     & Ring-PSNR$\uparrow$ & Ring-SSIM$\uparrow$                                          \\
        \midrule
        pix2pix      & 27.530              & 0.900               & 26.740             & 0.699             \\
        MIGAN        & 46.450              & 0.990               & 37.060             & 0.878             \\
        TMIM         & 41.800              & \underline{0.994}   & 35.250             & 0.845             \\
        AMIR         & \underline{47.090}  & 0.990               & \textbf{43.560}    & 0.831             \\
        ViTEraser    & 32.130              & 0.968               & 35.700             & \underline{0.921} \\
        SD1.5        & 29.540              & 0.905               & 26.440             & 0.754             \\
        SD2          & 30.890              & 0.872               & 26.870             & 0.701             \\
        \textbf{CSG} & \textbf{49.110}     & \textbf{0.997}      & \underline{37.660} & \textbf{0.945}    \\
        \bottomrule
    \end{tabular}
    \caption{Background and transition-ring fidelity on the 1,000-pair
        ultrasound test set. Background metrics are computed outside the
        ground-truth annotation mask. Ring metrics are computed in the
        8-pixel outward transition ring. Best values in each column are shown
        in bold and second-best values are underlined.}
    \label{tab:background_ring}
\end{table*}

CSG achieves the highest background fidelity under both metrics and also
obtains the highest Ring-SSIM. AMIR achieves the highest Ring-PSNR, with CSG
second. The two metrics therefore capture complementary aspects of boundary
quality rather than yielding the same ranking.

\subsection{Token-Selection Recall}

We report token-selection recall on the 400-pair ultrasound validation set (400
clean--marked pairs with corresponding masks). For a \(1024\times1024\) input with patch size
16, the latent grid is \(64\times64\). A ground-truth patch is considered
positive if any annotation pixel falls within it. A patch is selected if the
segmentation score exceeds \(\theta_s = 0.15\) or the mean Channel Gate value
exceeds \(\theta_g = 0.8\) (i.e.\ \(\mathcal{T} = \mathcal{T}_{\text{seg}}
\cup \{i : \bar{g}_i > \theta_g\}\), as defined in the main paper). Recall is
computed by accumulating TP and FN across all 400 images:
\[
    \text{Recall} = \frac{\sum \text{TP}}{\sum \text{TP} + \sum \text{FN}}.
\]

Table~\ref{tab:recall} summarizes the results. The final patch selection
maintains strong localization performance. Adding the Channel Gate extends the
segmentation-based selection with additional tokens and does improve recall,
although the increase is small. This indicates that the gate recovers some
annotation-related patches missed by segmentation alone, but the added support
does not improve precision. The ROI reconstruction results show a more
noticeable improvement than this small change in patch-level recall, motivating
the fixed-selection diagnostic below.

\begin{table}[ht]
    \centering
    \small
    \begin{tabular}{lrrr}
        \toprule
        Method                 & Precision & Recall   & F1       \\
        \midrule
        Segmentation only      & 90.26\%   & 96.39\%  & 93.22\%  \\
        + Channel Gate (final) & 88.59\%   & 96.41\%  & 92.33\%  \\
        \bottomrule
    \end{tabular}
    \caption{Patch-level token-selection recall on the 400-pair ultrasound validation set.}
    \label{tab:recall}
\end{table}

\textbf{Pixel-level annotation coverage.} Complementing the patch-level target
recall in Table~\ref{tab:recall}, we also measure micro-averaged pixel-level
recall of ground-truth annotation pixels on the 400-pair ultrasound validation
set when projecting each selection stage back to the original image grid
(Table~\ref{tab:pixel_recall}). Starting from the segmentation head's pixel
predictions at \(\theta_s = 0.15\) (98.02\% recall over 0.80\% of image area),
token-grid pooling, Channel-Gate augmentation, and context dilation (\(r = 1\))
progressively raise annotation-pixel recall to 99.00\% while covering only
4.44\% of total image pixels.

\begin{table}[!htb]
    \centering
    \footnotesize
    \setlength{\tabcolsep}{4pt}
    \begin{tabular}{@{}lrr@{}}
        \toprule
        Selection stage & Pixel recall & Area fraction \\
        \midrule
        Segmentation pixels (\(\theta_s = 0.15\))        & 98.02\% & 0.80\% \\
        Target tokens, seg.\ only (\(\mathcal{T}_{\mathrm{seg}}\)) & 98.74\% & 1.92\% \\
        Target tokens, seg.\ + gate (\(\mathcal{T}\))    & 98.84\% & 1.93\% \\
        Final sparse support (\(\mathcal{T}\cup\mathcal{C}\), \(r = 1\)) & \textbf{99.00\%} & 4.44\% \\
        \bottomrule
    \end{tabular}
    \caption{Micro-averaged pixel-level annotation recall and covered image
        area across selection stages on the 400-pair ultrasound validation set.}
    \label{tab:pixel_recall}
\end{table}

To separate the effect of channel-wise gating from that of expanded token
selection, we perform a two-stage fixed-selection diagnostic using 40-epoch
checkpoints. First, we compare \textbf{+C+S} with the CSG checkpoint while
using the same segmentation-only selection set \textbf{S} at inference.
Because both configurations process the same tokens, this comparison controls
for the effect of selection recall and primarily evaluates the contribution of
the Channel Gate. The CSG checkpoint shows a clear improvement in both ROI
PSNR and ROI SSIM under this fixed selection. Second, using the same CSG
checkpoint, we compare \textbf{S} with the expanded \textbf{S+G} selection.
The additional token selection accounts for only a small fraction of the total
ROI improvement, approximately 6--7\% for both ROI metrics. These results
suggest that the increase in recall contributes to the ROI improvement, but
does not account for most of the gain observed with the Channel Gate.

\begin{table}[ht]
    \centering
    \small
    \setlength{\tabcolsep}{6pt}
    \begin{tabular}{@{}lrr@{}}
        \toprule
        Configuration & PSNR$_{\mathrm{ROI}}\!\uparrow$
                      & SSIM$_{\mathrm{ROI}}\!\uparrow$ \\
        \midrule
        +C+S (S)      & 28.160 & 0.859 \\
        +C+S+G (S)    & 29.240 & 0.874 \\
        +C+S+G (S+G)  & 29.310 & 0.875 \\
        \bottomrule
    \end{tabular}
    \caption{Fixed-selection diagnostic of adaptive channel-wise noise
        weighting on the annotation ROI. All rows use 40-epoch checkpoints.
        \textbf{S} denotes segmentation-only token selection, and \textbf{S+G}
        denotes selection augmented by the Channel Gate. The middle and last
        rows use the same CSG checkpoint and differ only in inference-time
        selection. The first row is the \textbf{+C+S} component-ablation
        result.}
    \label{tab:fixed_selection_gate}
\end{table}

\subsection{Baseline Training and Mask Protocol}

\textbf{Baseline training protocol.} All compared baselines are trained on the
same paired training sets at \(1024 \times 1024\) resolution, with model
checkpoints selected according to validation performance. Mask-guided
inpainting baselines (MIGAN~\citep{sargsyan2023migan},
SD1.5~\citep{rombach2022sd}, and SD2~\citep{rombach2022sd}) are trained using
ground-truth annotation masks and apply their native region-blending procedure
at inference. Specifically, SD1.5 and SD2 are adapted from pretrained
inpainting checkpoints via LoRA fine-tuning conditioned on the annotated image,
the binary annotation mask, and a modality text prompt (e.g., ``an ultrasound
image'' for ultrasound), with early stopping on two GPUs (12 hours for SD1.5
and 6 hours for SD2).

\textbf{Mask protocol for mask-guided baselines.} Among the compared methods,
SD1.5~\citep{rombach2022sd}, SD2~\citep{rombach2022sd}, and
MIGAN~\citep{sargsyan2023migan} are inpainting models
that require a binary annotation mask at inference time to specify the region
to be inpainted.
All other baselines (pix2pix~\citep{pix2pix2017}, TMIM~\citep{wang2024tmim}, ViTEraser~\citep{peng2024viteraser}, AMIR~\citep{yang2024amir}) and CSG itself
operate without an external mask at inference: they take only the marked image
as input.
CSG can operate without an external mask because the annotation region is
localized implicitly by the segmentation head and Channel Gate, without
requiring any user-supplied or separately predicted mask.

To evaluate the impact of mask quality on the mask-guided baselines, we
test three mask-input settings:
(1)~\textbf{nnU-Net predicted mask}: a separately trained nnU-Net segmentation
model is applied to each test image to produce the annotation mask;
(2)~\textbf{CSG predicted mask}: the mask output by CSG's own segmentation head
(thresholded at 0.5);
(3)~\textbf{Ground-truth (GT) mask}: the oracle mask derived from the
paired-image differencing pipeline described above, which
is unavailable at deployment and serves as an oracle-mask reference for the
mask-guided baselines under this evaluation protocol.
The three settings together quantify how much of the performance gap arises
under this protocol from mask prediction errors versus the performance obtained
with the tested mask-guided restoration models.

\begin{table*}[!htb]
    \centering
    \small
    \begin{tabular}{@{}llrrrrrr@{}}
        \toprule
        Method & Mask source
               & PSNR$_{\mathrm{ROI}}\!\uparrow$ & SSIM$_{\mathrm{ROI}}\!\uparrow$ & LPIPS$_{\mathrm{ROI}}\!\downarrow$
               & PSNR$\uparrow$                  & SSIM$\uparrow$                  & LPIPS$\downarrow$                                                            \\
        \midrule
        MIGAN  & nnU-Net                         & 23.440                          & 0.661                              & 0.300          & 41.380 & 0.987 & 0.019 \\
        MIGAN  & CSG                             & 25.710                          & 0.740                              & 0.241          & 42.440 & 0.987 & 0.017 \\
        MIGAN  & GT                              & 26.810                          & 0.752                              & 0.240          & 43.750 & 0.988 & 0.016 \\
        \midrule
        SD1.5  & nnU-Net                         & 20.470                          & 0.695                              & 0.207          & 29.110 & 0.902 & 0.056 \\
        SD1.5  & CSG                             & 21.740                          & 0.733                              & 0.175          & 29.230 & 0.903 & 0.054 \\
        SD1.5  & GT                              & 22.443                          & 0.763                              & 0.140          & 29.378 & 0.902 & 0.053 \\
        \midrule
        SD2    & nnU-Net                         & 19.500                          & 0.591                              & 0.253          & 29.590 & 0.867 & 0.043 \\
        SD2    & CSG                             & 20.960                          & 0.630                              & 0.223          & 29.740 & 0.868 & 0.042 \\
        SD2    & GT                              & 21.640                          & 0.658                              & 0.185          & 29.959 & 0.867 & 0.040 \\
        \midrule
        CSG    & ---                             & \textbf{30.620}                 & \textbf{0.891}                     & \textbf{0.101}
               & \textbf{44.750}                 & \textbf{0.989}                  & \textbf{0.013}                                                               \\
        \bottomrule
    \end{tabular}
    \caption{Mask-ablation results on the ultrasound test set (1,000 pairs).
        For mask-guided methods (SD1.5, SD2, MIGAN), we report results under
        three mask-input settings: nnU-Net predicted, CSG predicted, and
        ground-truth (GT). CSG does not require an external mask at inference.
        Best results per metric are shown in bold.}
    \label{tab:mask_ablation}
\end{table*}

\begin{table*}[!htb]
    \centering
    \small
    \setlength{\tabcolsep}{3pt}
    \begin{tabular*}{\textwidth}{@{\extracolsep{\fill}}lrrrrrr@{}}
        \toprule
        Method
        & PSNR$_{\mathrm{ROI}}\!\uparrow$
        & SSIM$_{\mathrm{ROI}}\!\uparrow$
        & LPIPS$_{\mathrm{ROI}}\!\downarrow$
        & PSNR$\uparrow$
        & SSIM$\uparrow$
        & LPIPS$\downarrow$ \\
        \midrule
        pix2pix
        & 19.370 $\pm$ 6.100 & 0.549 $\pm$ 0.236 & 0.514 $\pm$ 0.216
        & 27.190 $\pm$ 3.330 & 0.897 $\pm$ 0.063 & 0.235 $\pm$ 0.069 \\
        MIGAN
        & 23.440 $\pm$ 7.350 & 0.661 $\pm$ 0.229 & 0.300 $\pm$ 0.189
        & 41.380 $\pm$ 6.750 & 0.987 $\pm$ 0.030 & 0.019 $\pm$ 0.026 \\
        TMIM
        & 25.510 $\pm$ 6.960 & 0.649 $\pm$ 0.167 & 0.214 $\pm$ 0.169
        & 39.560 $\pm$ 6.920 & 0.989 $\pm$ 0.030 & 0.016 $\pm$ 0.027 \\
        AMIR
        & 18.100 $\pm$ 9.060 & 0.427 $\pm$ 0.256 & 0.585 $\pm$ 0.194
        & 36.620 $\pm$ 8.870 & 0.983 $\pm$ 0.031 & 0.032 $\pm$ 0.029 \\
        ViTEraser
        & 28.460 $\pm$ 7.030 & 0.800 $\pm$ 0.149 & 0.187 $\pm$ 0.137
        & 31.870 $\pm$ 3.580 & 0.966 $\pm$ 0.032 & 0.062 $\pm$ 0.028 \\
        SD1.5
        & 20.470 $\pm$ 5.780 & 0.695 $\pm$ 0.214 & 0.207 $\pm$ 0.192
        & 29.110 $\pm$ 2.170 & 0.902 $\pm$ 0.038 & 0.056 $\pm$ 0.025 \\
        SD2
        & 19.500 $\pm$ 7.620 & 0.591 $\pm$ 0.228 & 0.253 $\pm$ 0.260
        & 29.590 $\pm$ 3.630 & 0.867 $\pm$ 0.040 & 0.043 $\pm$ 0.027 \\
        \midrule
        \textbf{CSG}
        & \textbf{30.790 $\pm$ 7.790}
        & \textbf{0.889 $\pm$ 0.128}
        & \textbf{0.094 $\pm$ 0.127}
        & \textbf{45.480 $\pm$ 8.240}
        & \textbf{0.994 $\pm$ 0.030}
        & \textbf{0.011 $\pm$ 0.025} \\
        \bottomrule
    \end{tabular*}
    \caption{Sample-wise evaluation on the 1,000-pair ultrasound test set.
        Each entry reports the mean $\pm$ sample standard deviation computed
        over the per-image metrics from canonical single-run inference. The
        standard deviation reflects variation in sample difficulty and model
        performance across test images; it is not repeated-seed variance and
        does not constitute a statistical significance test. Best results per
        metric are shown in bold.}
    \label{tab:sample_wise}
\end{table*}

Table~\ref{tab:mask_ablation} reports the full quantitative comparison on the
1,000-pair ultrasound test set. The nnU-Net entries in this table are
downstream restoration results obtained by supplying the nnU-Net-predicted
masks to the mask-guided inpainting baselines. Although the separately trained nnU-Net achieves high pixel-level validation
Dice, its segmentation score is not directly comparable to CSG's
token-selection metrics: CSG uses a recall-oriented expanded target for token
selection, whereas nnU-Net uses the unexpanded pixel-level ground-truth mask.
Thus, part of the difference in mask precision may arise from the different
target construction and training objectives.
Under the restoration protocol in Table~\ref{tab:mask_ablation}, the
CSG-predicted mask generally produces better results than the nnU-Net mask
across the three inpainting baselines. MIGAN benefits from replacing the
nnU-Net mask with the GT mask, and SD1.5 and SD2 show a similar but smaller
trend. However, even with the oracle GT mask, all three mask-guided baselines
remain below CSG without an external mask. This suggests that mask quality
affects downstream restoration, but does not by itself explain the remaining
performance gap.
Note that the CSG entries in Table~\ref{tab:mask_ablation},
Table~\ref{tab:sample_wise}, and Table~\ref{tab:seed_stability} correspond to
their respective evaluation runs and protocols, so minor numerical differences
across tables are expected.

\subsection{Sample-wise Evaluation}

To characterize image-to-image variation on the ultrasound test set, we use
the canonical single-inference result of each method for each test image.
Metrics are computed independently for all 1,000 test images and then
summarized by the mean $\pm$ sample standard deviation. For the mask-guided
inpainting baselines (SD1.5, SD2, MIGAN), the values correspond to the
nnU-Net predicted-mask setting of Table~\ref{tab:mask_ablation}.

CSG achieves the best mean value on all six reported metrics, including both
ROI and full-image fidelity. Compared with the strongest non-CSG baseline,
CSG improves on all ROI metrics.
It also achieves the best global PSNR, SSIM, and LPIPS.
The reported standard deviations reflect variation across test-image
difficulty rather than repeated-seed uncertainty; they therefore characterize
sample-wise variation and do not constitute statistical significance evidence.

\subsection{Repeated-Seed Inference}

To assess sensitivity to inference randomness, we repeat inference with five
seeds for each method on the same 1,000-pair ultrasound test set. Table~\ref{tab:seed_stability}
reports the mean and standard deviation across the five inference-seed runs.

\begin{table*}[!htb]
    \centering
    \small
    \setlength{\tabcolsep}{3pt}
    \begin{tabular*}{\textwidth}{@{\extracolsep{\fill}}lrrrrrr@{}}
        \toprule
        Method
        & PSNR$_{\mathrm{ROI}}\!\uparrow$
        & SSIM$_{\mathrm{ROI}}\!\uparrow$
        & LPIPS$_{\mathrm{ROI}}\!\downarrow$
        & PSNR$\!\uparrow$
        & SSIM$\!\uparrow$
        & LPIPS$\!\downarrow$ \\
        \midrule
        pix2pix
        & 18.4923 $\pm$ 0.0531 & 0.4984 $\pm$ 0.0023 & 0.5690 $\pm$ 0.0030
        & 27.1755 $\pm$ 0.0179 & 0.8969 $\pm$ 0.0003 & 0.2354 $\pm$ 0.0003 \\
        MIGAN
        & 23.4547 $\pm$ 0.0202 & 0.6553 $\pm$ 0.0011 & 0.3104 $\pm$ 0.0010
        & 41.2415 $\pm$ 0.0224 & 0.9853 $\pm$ 0.0000 & 0.0201 $\pm$ 0.0000 \\
        TMIM
        & 25.2476 $\pm$ 0.0335 & 0.6311 $\pm$ 0.0019 & 0.2226 $\pm$ 0.0014
        & 38.9371 $\pm$ 0.0623 & 0.9854 $\pm$ 0.0002 & 0.0190 $\pm$ 0.0002 \\
        AMIR
        & 18.2404 $\pm$ 0.0220 & 0.4131 $\pm$ 0.0007 & 0.5851 $\pm$ 0.0010
        & 36.4998 $\pm$ 0.0168 & 0.9813 $\pm$ 0.0000 & 0.0328 $\pm$ 0.0001 \\
        ViTEraser
        & 28.3420 $\pm$ 0.0069 & 0.7918 $\pm$ 0.0003 & 0.1916 $\pm$ 0.0003
        & 31.8373 $\pm$ 0.0006 & 0.9650 $\pm$ 0.0000 & 0.0626 $\pm$ 0.0000 \\
        SD1.5
        & 20.0825 $\pm$ 0.0569 & 0.6781 $\pm$ 0.0013 & 0.2276 $\pm$ 0.0020
        & 28.9562 $\pm$ 0.0092 & 0.9018 $\pm$ 0.0002 & 0.0585 $\pm$ 0.0001 \\
        SD2
        & 18.9228 $\pm$ 0.0438 & 0.5733 $\pm$ 0.0015 & 0.2905 $\pm$ 0.0014
        & 29.3139 $\pm$ 0.0271 & 0.8672 $\pm$ 0.0001 & 0.0465 $\pm$ 0.0001 \\
        \midrule
        \textbf{CSG}
        & \textbf{30.6408 $\pm$ 0.0200} & \textbf{0.8872 $\pm$ 0.0003}
        & \textbf{0.0975 $\pm$ 0.0003}
        & \textbf{43.4884 $\pm$ 0.0339} & \textbf{0.9908 $\pm$ 0.0001}
        & \textbf{0.0139 $\pm$ 0.0001} \\
        \bottomrule
    \end{tabular*}
    \caption{Repeated-seed inference results on the 1,000-pair ultrasound
        test set. Each entry reports the mean $\pm$ standard deviation across
        five inference-seed runs.}
    \label{tab:seed_stability}
\end{table*}

Across all six metrics, the variation across inference seeds is small compared
with image-to-image variation, and CSG consistently ranks first. This confirms
that the performance advantage is stable across stochastic inference
realizations rather than tied to a single random seed.

\subsection{Paired Statistical Comparisons}

\begin{table*}[!htb]
    \centering
    \footnotesize
    \renewcommand{\arraystretch}{0.92}
    \setlength{\tabcolsep}{2.5pt}
    \begin{tabular*}{\textwidth}{@{\extracolsep{\fill}}lrlrl@{}}
        \toprule
        Baseline & \(\bar{d}\) & 95\% CI & \(W\) & \(p_{\mathrm{Holm}}\) \\
        \midrule
        \multicolumn{5}{@{}l}{\textit{PSNR$_{\mathrm{ROI}}\!\uparrow$}} \\
        \cmidrule(lr){1-5}
        AMIR      & +12.690 & [12.140, 13.220] & 6188  & \(9.300\times 10^{-157}\) \\
        MIGAN     & +7.350  & [7.030, 7.690]   & 2502  & \(2.930\times 10^{-161}\) \\
        pix2pix   & +11.420 & [11.000, 11.830] & 3578  & \(5.710\times 10^{-160}\) \\
        SD1.5     & +10.320 & [9.990, 10.650]  & 1358  & \(1.360\times 10^{-162}\) \\
        SD2       & +11.290 & [10.780, 11.810] & 1413  & \(1.370\times 10^{-162}\) \\
        TMIM      & +5.280  & [4.990, 5.560]   & 11772 & \(6.500\times 10^{-150}\) \\
        ViTEraser & +2.340  & [2.150, 2.530]   & 44402 & \(1.990\times 10^{-112}\) \\
        \addlinespace[1pt]
        \multicolumn{5}{@{}l}{\textit{SSIM$_{\mathrm{ROI}}\!\uparrow$}} \\
        \cmidrule(lr){1-5}
        AMIR      & +0.462 & [0.446, 0.479] & 1263  & \(2.920\times 10^{-163}\) \\
        MIGAN     & +0.228 & [0.216, 0.240] & 375   & \(5.120\times 10^{-164}\) \\
        pix2pix   & +0.340 & [0.327, 0.352] & 280   & \(4.620\times 10^{-164}\) \\
        SD1.5     & +0.194 & [0.184, 0.203] & 1043  & \(2.270\times 10^{-163}\) \\
        SD2       & +0.298 & [0.285, 0.311] & 145   & \(3.600\times 10^{-164}\) \\
        TMIM      & +0.240 & [0.231, 0.250] & 688   & \(1.050\times 10^{-163}\) \\
        ViTEraser & +0.089 & [0.083, 0.096] & 24988 & \(3.040\times 10^{-134}\) \\
        \addlinespace[1pt]
        \multicolumn{5}{@{}l}{\textit{LPIPS$_{\mathrm{ROI}}\!\downarrow$}} \\
        \cmidrule(lr){1-5}
        AMIR      & -0.491 & [-0.505, -0.478] & 515   & \(9.350\times 10^{-164}\) \\
        MIGAN     & -0.206 & [-0.216, -0.196] & 3708  & \(1.050\times 10^{-159}\) \\
        pix2pix   & -0.420 & [-0.432, -0.407] & 147   & \(3.620\times 10^{-164}\) \\
        SD1.5     & -0.113 & [-0.123, -0.105] & 25038 & \(1.040\times 10^{-133}\) \\
        SD2       & -0.159 & [-0.175, -0.144] & 40537 & \(2.580\times 10^{-116}\) \\
        TMIM      & -0.120 & [-0.128, -0.113] & 12647 & \(1.580\times 10^{-148}\) \\
        ViTEraser & -0.093 & [-0.100, -0.086] & 40630 & \(2.580\times 10^{-116}\) \\
        \midrule
        \multicolumn{5}{@{}l}{\textit{PSNR$\!\uparrow$}} \\
        \cmidrule(lr){1-5}
        AMIR      & +8.860  & [8.300, 9.430]   & 38028  & \(6.750\times 10^{-119}\) \\
        MIGAN     & +4.100  & [3.630, 4.550]   & 101191 & \(7.550\times 10^{-60}\) \\
        pix2pix   & +18.290 & [17.800, 18.780] & 2      & \(2.340\times 10^{-164}\) \\
        SD1.5     & +16.370 & [15.870, 16.860] & 10     & \(2.340\times 10^{-164}\) \\
        SD2       & +15.880 & [15.410, 16.370] & 14     & \(2.340\times 10^{-164}\) \\
        TMIM      & +5.910  & [5.400, 6.430]   & 80276  & \(5.770\times 10^{-77}\) \\
        ViTEraser & +13.610 & [13.130, 14.080] & 105    & \(2.340\times 10^{-164}\) \\
        \addlinespace[1pt]
        \multicolumn{5}{@{}l}{\textit{SSIM$\!\uparrow$}} \\
        \cmidrule(lr){1-5}
        AMIR      & +0.012 & [0.011, 0.012] & 17217 & \(4.780\times 10^{-143}\) \\
        MIGAN     & +0.008 & [0.007, 0.008] & 36364 & \(3.190\times 10^{-121}\) \\
        pix2pix   & +0.098 & [0.094, 0.101] & 0     & \(2.330\times 10^{-164}\) \\
        SD1.5     & +0.092 & [0.091, 0.094] & 1     & \(2.330\times 10^{-164}\) \\
        SD2       & +0.127 & [0.125, 0.129] & 1     & \(2.330\times 10^{-164}\) \\
        TMIM      & +0.005 & [0.005, 0.006] & 23750 & \(2.120\times 10^{-135}\) \\
        ViTEraser & +0.028 & [0.028, 0.029] & 1     & \(2.330\times 10^{-164}\) \\
        \addlinespace[1pt]
        \multicolumn{5}{@{}l}{\textit{LPIPS$\!\downarrow$}} \\
        \cmidrule(lr){1-5}
        AMIR      & -0.021 & [-0.023, -0.020] & 11286  & \(2.420\times 10^{-150}\) \\
        MIGAN     & -0.009 & [-0.010, -0.008] & 60138  & \(7.010\times 10^{-96}\) \\
        pix2pix   & -0.225 & [-0.229, -0.221] & 0      & \(2.330\times 10^{-164}\) \\
        SD1.5     & -0.045 & [-0.046, -0.045] & 1      & \(2.330\times 10^{-164}\) \\
        SD2       & -0.033 & [-0.033, -0.032] & 104    & \(2.330\times 10^{-164}\) \\
        TMIM      & -0.006 & [-0.006, -0.005] & 127806 & \(5.800\times 10^{-41}\) \\
        ViTEraser & -0.052 & [-0.053, -0.051] & 0      & \(2.330\times 10^{-164}\) \\
        \bottomrule
    \end{tabular*}
    \caption{Paired statistical comparisons on the ultrasound test set
        (\(n=1{,}000\)). The mean difference \(\bar d\) is CSG minus the
        baseline; intervals are paired-bootstrap 95\% CIs. \(W\) and
        \(p_{\mathrm{Holm}}\) are from two-sided paired Wilcoxon tests with
        Holm adjustment within each metric. Positive differences favor CSG for
        PSNR and SSIM, whereas negative differences favor CSG for LPIPS.}
    \label{tab:paired_stats}
\end{table*}

We assess the statistical significance of the paired comparisons on the
1,000-pair ultrasound test set. For each image \(i\), baseline, and metric,
we define the paired difference as
\(d_i=\mathrm{CSG}_i-\mathrm{baseline}_i\). We report the mean paired
difference \(\bar{d}=n^{-1}\sum_i d_i\) and a paired-bootstrap 95\% confidence
interval for \(\bar{d}\). Statistical significance is assessed using a
two-sided paired Wilcoxon signed-rank test on the image-level differences
\(\{d_i\}\), with asymptotic p-values. Holm correction is applied separately
within each metric across the seven baseline comparisons, and the table
reports the Holm-adjusted p-values.

Table~\ref{tab:paired_stats} reports the complete set of comparisons. All 42
paired comparisons are statistically significant after Holm correction,
and every confidence interval excludes zero. The smallest ROI advantage occurs
against ViTEraser, while the largest
ROI-PSNR improvement is observed against AMIR. These results show that CSG's
advantage is consistent across both restoration-region and full-image metrics
on this test set and across the evaluated baselines, rather than being caused
by a single metric or baseline.

\subsection{Cross-Modal Perceptual Fidelity (LPIPS)}
\label{sec:multimodal_lpips}

Complementing Table~2 of the main paper,
Table~\ref{tab:multimodal_lpips} reports full-image (Global) and
annotation-region (ROI) LPIPS across all eight methods on the 3,000-pair
CT, MRI, and X-ray test benchmark (1,737 CT, 614 MRI, and 649 X-ray pairs).
Consistent with the PSNR$_{\mathrm{ROI}}$ and SSIM$_{\mathrm{ROI}}$ rankings in
the main paper, CSG achieves the lowest ROI LPIPS on every modality,
outperforming the runner-up baseline by substantial margins in perceptual
annotation-region restoration. Its slightly higher global LPIPS relative to
AMIR and TMIM reflects the use of direct decoder outputs without pixel-space
compositing on this benchmark.

\begin{table}[!htb]
    \centering
    \small
    \setlength{\tabcolsep}{3pt}
    \begin{tabular}{@{}lcccccc@{}}
        \toprule
        & \multicolumn{2}{c}{CT} & \multicolumn{2}{c}{MRI} & \multicolumn{2}{c}{X-ray} \\
        \cmidrule(lr){2-3}\cmidrule(lr){4-5}\cmidrule(lr){6-7}
        Method & Global$\downarrow$ & ROI$\downarrow$
               & Global$\downarrow$ & ROI$\downarrow$
               & Global$\downarrow$ & ROI$\downarrow$ \\
        \midrule
        AMIR      & 0.008 & 0.214 & 0.007 & 0.119 & 0.021 & 0.648 \\
        MIGAN     & 0.030 & 0.568 & 0.023 & 0.378 & 0.026 & 0.730 \\
        pix2pix   & 0.100 & 0.545 & 0.095 & 0.261 & 0.306 & 0.740 \\
        SD1.5     & 0.051 & 0.378 & 0.059 & 0.272 & 0.060 & 0.380 \\
        SD2       & 0.048 & 0.414 & 0.054 & 0.268 & 0.060 & 0.400 \\
        TMIM      & 0.008 & 0.171 & 0.008 & 0.108 & 0.021 & 0.523 \\
        ViTEraser & 0.030 & 0.498 & 0.025 & 0.265 & 0.161 & 0.824 \\
        \midrule
        \textbf{CSG} & 0.018 & \textbf{0.072} & 0.010 & \textbf{0.073} & 0.071 & \textbf{0.305} \\
        \bottomrule
    \end{tabular}
    \caption{Global and annotation-region (ROI) LPIPS on the 3,000-pair CT,
        MRI, and X-ray benchmark (complementing Table~2 of the main paper;
        direct decoder outputs for CSG). Best ROI LPIPS values are bolded.}
    \label{tab:multimodal_lpips}
\end{table}

\subsection{Blinded Expert Preference Evaluation}
\label{sec:expert_blind}

To complement pixel-level metrics with clinical visual assessment, we conducted
a blinded preference study comparing CSG against the strongest pixel-space
baseline, ViTEraser~\citep{peng2024viteraser}, on 50 randomly sampled images
from the clinical ultrasound test set with paired clean references. Ten
ultrasound experts independently reviewed each pair in randomized order (500
total votes) and selected the preferred restoration or marked a tie. Across all 500 votes, CSG is strongly preferred over ViTEraser, achieving
78.3\% preference among non-tie judgments (Table~\ref{tab:expert_blind}).
Qualitatively, experts observed few anatomical hallucinations in CSG outputs:
remaining CSG errors primarily appeared as mild local blur, whereas ViTEraser
failures more frequently exhibited residual or repetitive texture artifacts.

\begin{table}[!htb]
    \centering
    \footnotesize
    \setlength{\tabcolsep}{3.5pt}
    \begin{tabular}{@{}lrrrr@{}}
        \toprule
        Comparison & CSG Wins & Ties & ViTEraser & Non-Tie Pref. \\
        \midrule
        CSG vs.\ ViTEraser & 246 & 186 & 68 & \textbf{78.3\%} \\
        \bottomrule
    \end{tabular}
    \caption{Blinded preference comparison by 10 ultrasound experts on 50
        randomly sampled ultrasound test images with clean references (500
        total votes).}
    \label{tab:expert_blind}
\end{table}

\subsection{Additional Case-Isolated Ultrasound Evaluation}
\label{sec:case_isolated_us}

Because patient identifiers were removed during de-identification of the main
clinical ultrasound set, we further evaluated all compared methods on 200 newly
collected case-isolated hospital ultrasound pairs
(Table~\ref{tab:case_isolated_us}). Across all six ROI and full-image metrics, CSG ranks first, outperforming the
strongest baselines TMIM and ViTEraser by \(+2.23\)\,dB and \(+4.38\)\,dB in
\(\mathrm{PSNR}_{\mathrm{ROI}}\), respectively, while also achieving the
lowest perceptual error across both ROI and full-image LPIPS. These results
confirm that CSG's restoration advantage holds on unseen, case-isolated
clinical ultrasound data.

\begin{table*}[!htb]
    \centering
    \small
    \begin{tabular*}{\textwidth}{@{\extracolsep{\fill}}lrrrrrr}
        \toprule
        Method
        & PSNR$_{\mathrm{ROI}}\!\uparrow$ & SSIM$_{\mathrm{ROI}}\!\uparrow$ & LPIPS$_{\mathrm{ROI}}\!\downarrow$
        & PSNR$\uparrow$ & SSIM$\uparrow$ & LPIPS$\downarrow$ \\
        \midrule
        AMIR~\citep{yang2024amir}           & 20.92 & 0.721 & 0.271 & 40.72 & 0.992 & 0.017 \\
        MIGAN~\citep{sargsyan2023migan}     & 19.99 & 0.632 & 0.211 & 41.36 & 0.992 & 0.012 \\
        pix2pix~\citep{pix2pix2017}         & 20.05 & 0.616 & 0.501 & 31.76 & 0.893 & 0.242 \\
        SD1.5~\citep{rombach2022sd}         & 15.47 & 0.467 & 0.302 & 31.24 & 0.880 & 0.061 \\
        SD2~\citep{rombach2022sd}           & 17.67 & 0.511 & 0.215 & 32.44 & 0.845 & 0.045 \\
        TMIM~\citep{wang2024tmim}           & 27.34 & 0.785 & 0.151 & 45.39 & 0.992 & 0.010 \\
        ViTEraser~\citep{peng2024viteraser} & 25.19 & 0.817 & 0.297 & 37.17 & 0.968 & 0.138 \\
        \midrule
        \textbf{CSG}                        & \textbf{29.57} & \textbf{0.865} & \textbf{0.130}
                                            & \textbf{46.25} & \textbf{0.993} & \textbf{0.009} \\
        \bottomrule
    \end{tabular*}
    \caption{Quantitative comparison on the 200 newly collected case-isolated
        hospital ultrasound pairs. ROI and global PSNR/SSIM/LPIPS are reported;
        best results are shown in bold.}
    \label{tab:case_isolated_us}
\end{table*}

\subsection{Downstream Task Evaluation}
\label{sec:downstream_protocol}

To substantiate the downstream motivation shown in Figure~1 of the main paper,
we evaluate lesion detection and lesion segmentation on our kidney ultrasound
subsets under three training-data conditions: original clean images
(\textbf{Clean}), device-annotated images (\textbf{Annotation}), and
de-annotated images generated by CSG without external masks at inference
(\textbf{CSG}), along with an additional detection baseline trained on
ViTEraser-de-annotated images. For each task, all training conditions share identical
ground-truth task labels, model architectures, optimization settings, and the
same held-out clean validation set.

\textbf{Detection (LW-DETR).} The kidney ultrasound detection subset contains
approximately 4.4k training and 1.1k validation images. Following the official
LW-DETR configuration, we train for up to 150 epochs with a learning rate of
\(1 \times 10^{-4}\), a batch size of 2 per GPU across 2 GPUs with a gradient
accumulation factor of 4, a weight decay of \(10^{-3}\), and random seed 42.
Early stopping is applied with patience 10, and the best validation checkpoint
is selected by mAP\(_{50}\).

\textbf{Segmentation (EoMT).} The kidney ultrasound segmentation subset
contains approximately 4.3k training and 1.1k validation images. Following the
official EoMT configuration with a DINOv3-S backbone, we train for up to 200
epochs with a learning rate of \(1 \times 10^{-4}\), a batch size of 24, and
random seed 42. Early stopping is applied with patience 10, and the best
validation checkpoint is selected by mDice.

\begin{figure*}[!htb]
    \centering
    \includegraphics[width=0.98\textwidth]{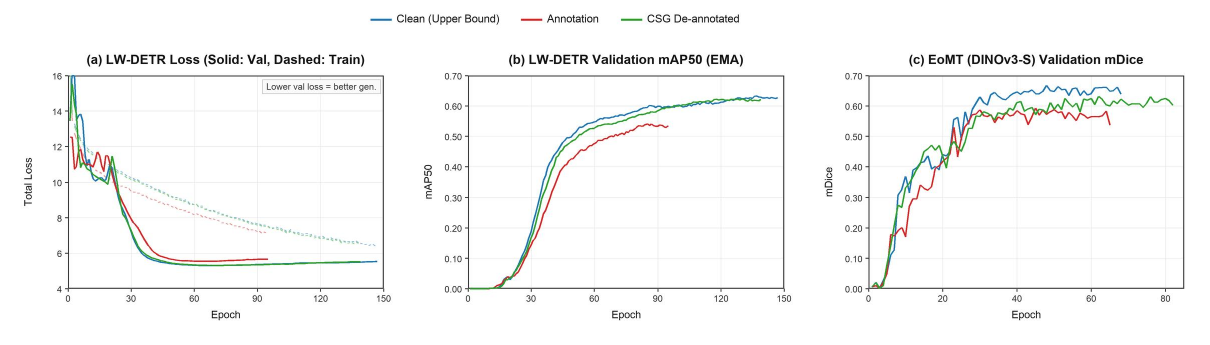}
    \caption{Optimization dynamics for downstream kidney ultrasound analysis
        (Figure~1 of the main paper). (a)~LW-DETR training (dashed) and
        validation (solid) total loss: Annotation training exhibits lower
        training loss yet higher validation loss on clean images, indicating
        shortcut overfitting. (b)~LW-DETR validation mAP\(_{50}\) (EMA).
        (c)~EoMT (DINOv3-S) validation mDice.}
    \label{fig:downstream_curves}
\end{figure*}

\textbf{Quantitative summary and optimization dynamics.}
Table~\ref{tab:downstream_quant} summarizes downstream performance across
training-data conditions, including an additional detection baseline trained on
images de-annotated by ViTEraser. Training on annotated images degrades both
detection (\(-0.106\)\,mAP\(_{50}\)) and segmentation (\(-0.076\)\,mDice) on
clean validation images; de-annotating the training data with CSG substantially
closes both gaps and outperforms ViTEraser-de-annotated training on detection
(\(+0.012\)\,mAP\(_{50}\)).
Figure~\ref{fig:downstream_curves} further shows the training and validation
trajectories. On LW-DETR, the \textbf{Annotation}-trained detector reaches a
lower training loss while suffering higher validation loss on clean images and
triggering early stopping at epoch~95---a classic signature of shortcut
overfitting to clinical calipers---whereas \textbf{CSG}-de-annotated training
tracks the \textbf{Clean} upper bound closely across epochs. On EoMT,
\textbf{CSG} remains consistently above \textbf{Annotation} throughout
convergence.

\begin{table}[!htb]
    \centering
    \footnotesize
    \setlength{\tabcolsep}{4pt}
    \begin{tabular}{@{}lcc@{}}
        \toprule
        Training Data & LW-DETR (mAP\(_{50}\!\uparrow\)) & EoMT (mDice\(\uparrow\)) \\
        \midrule
        Clean (upper bound) & 0.640 & 0.668 \\
        Annotation          & 0.534 & 0.592 \\
        ViTEraser           & 0.611 & --    \\
        \textbf{CSG}        & \textbf{0.623} & \textbf{0.631} \\
        \bottomrule
    \end{tabular}
    \caption{Downstream kidney ultrasound detection and segmentation results
        evaluated on the same held-out clean validation set (corresponding to
        Figure~1 of the main paper). Best de-annotation results are bolded.}
    \label{tab:downstream_quant}
\end{table}

\begin{figure*}[!htb]
    \centering
    \includegraphics[width=0.96\textwidth]{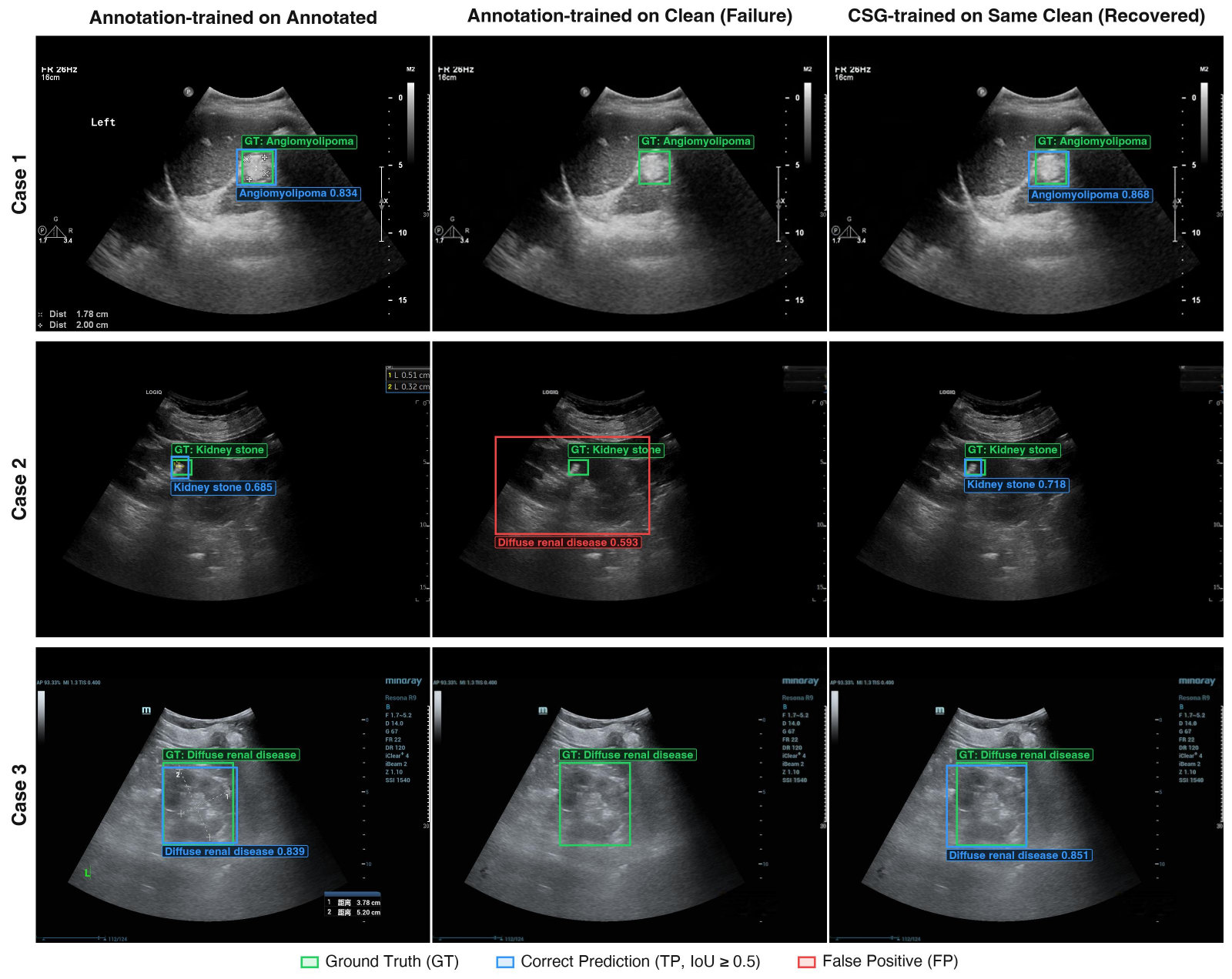}
    \caption{Representative downstream detection shortcut failures recovered by
        training LW-DETR on CSG-de-annotated images. Green boxes denote ground
        truth, blue boxes denote true positives (\(\mathrm{IoU} \ge 0.5\)),
        and red boxes denote false positives. Left: the Annotation-trained
        detector succeeds when clinical calipers are present. Middle: the same
        detector misses or misclassifies the lesion on the clean image. Right:
        the CSG-trained detector correctly localizes the lesion on the exact
        same clean image.}
    \label{fig:downstream_cases}
\end{figure*}

\textbf{Downstream failure-case recovery.} To examine how annotation shortcuts
cause downstream detection failures, we audited validation cases on which the
\textbf{Annotation}-trained LW-DETR detector predicts correctly when clinical
annotations are present (zero false positives and zero false negatives at
\(\mathrm{IoU} \ge 0.5\)) but fails on the corresponding clean image. Across
the validation set, 233 images exhibit this shortcut-induced failure mode.
Replacing the detector with the LW-DETR model trained on \textbf{CSG}-de-annotated
images---evaluated on the exact same clean validation images---recovers 110 of
these 233 failure cases (47.2\%). Figure~\ref{fig:downstream_cases} illustrates
three representative recoveries (angiomyolipoma, kidney stone, and diffuse
renal disease), where removing caliper shortcuts restores lesion localization on
clean clinical frames.

\section{Additional Results}

\subsection{Projector Dimensionality Ablation}

We ablate the compact latent dimension \(d'\) to assess the trade-off between
compression and reconstruction fidelity. The projector \(\mathbf{W} \in \mathbb{R}^{d \times d'}\)
maps the encoder's 768-dimensional tokens to the compact space. To isolate the
projector's representational capacity, we train it standalone (without the
decoder) by minimizing the round-trip reconstruction loss
\(\mathcal{L}_{\text{proj}} = \|(\mathbf{z}^h\mathbf{W})\mathbf{W}^{\top} - \mathbf{z}^h\|_2^2\),
where \(\mathbf{z}^h \in \mathbb{R}^{N \times d}\) are the frozen encoder tokens.
This measures how much encoder information is preserved after projection to
\(d'\) dimensions and lifting back to \(d\).

Table~\ref{tab:proj_dim} reports validation reconstruction loss (MSE) after
training the projector for 10--12 epochs with early stopping (patience 5) on
the 100-pair validation subset used by this standalone projector experiment.
The 384-dimensional projection achieves reconstruction quality close to the 512-dimensional variant
(1.21\(\times\) loss) while using a more compact latent representation, whereas
the 256-dimensional variant incurs a substantial fidelity drop
(3.40\(\times\) loss). Based on this ablation, we adopt
\(d' = 384\) as the default compact latent dimension in all main experiments.

\begin{table}[ht]
    \centering
    \small
    \begin{tabular}{ccc}
        \toprule
        \(d'\) (Latent dim) & Val Loss ($\times 10^{-4}$) & Relative      \\
        \midrule
        256                 & 10.630                      & 3.400$\times$ \\
        384                 & 3.760                       & 1.210$\times$ \\
        512                 & 3.120                       & 1.000$\times$ \\
        \bottomrule
    \end{tabular}
    \caption{Projector dimensionality ablation. Validation reconstruction loss
        (MSE) after projector training with early stopping.}
    \label{tab:proj_dim}
\end{table}

\subsection{Additional Component and Compression Ablations}
\label{sec:extra_component_ablations}

To further examine the role of each CSG component beyond the ultrasound
validation ablation in Table~3 of the main paper, we report four controlled
diagnostics covering test-set comparison against the full-grid \textbf{Plain}
variant, cross-modal component ablations on CT/MRI/X-ray, targeted ultrasound
controls (removing compression \textbf{C} and replacing the channel-wise gate
with a token-wise scalar gate), and a closed-form PCA compression comparison.

\textbf{Full-grid Plain baseline on the ultrasound test set.} Evaluated on the
1,000-pair ultrasound test set at 20 denoising steps (direct decoder output),
the full-grid \textbf{Plain} variant obtains
\(\mathrm{PSNR}_{\mathrm{ROI}} = 29.519\)\,dB,
\(\mathrm{SSIM}_{\mathrm{ROI}} = 0.873\), global \(\mathrm{PSNR} = 34.451\)\,dB,
and global \(\mathrm{SSIM} = 0.958\). Compared with CSG in Table~1 of the main
paper (\(\mathrm{PSNR}_{\mathrm{ROI}} = 30.62\)\,dB,
\(\mathrm{SSIM}_{\mathrm{ROI}} = 0.891\), global
\(\mathrm{PSNR} = 44.75\)\,dB, \(\mathrm{SSIM} = 0.989\)), CSG improves ROI
restoration by \(+1.10\)\,dB while substantially reducing DDT computation.

\textbf{Cross-modal component ablation (CT, MRI, and X-ray).}
Table~\ref{tab:mm_component_ablation} evaluates \textbf{Plain}, \textbf{+C},
\textbf{+C+S}, and full \textbf{CSG (+C+S+G)} on the jointly trained
multimodal benchmark (300-image balanced validation subset: 100 CT, 100 MRI,
and 100 X-ray pairs; 40-epoch EMA checkpoints; direct decoder outputs). Each
component provides a consistent ROI gain: adding latent compression
(\textbf{+C}) raises \(\mathrm{PSNR}_{\mathrm{ROI}}\) by \(+0.63\)\,dB,
sparse selection (\textbf{+C+S}) adds \(+1.61\)\,dB ROI and \(+3.65\)\,dB
global PSNR, and adaptive channel-wise gating (\textbf{CSG}) adds a further
\(+1.90\)\,dB ROI and \(+0.64\)\,dB global PSNR.

\begin{table}[!htb]
    \centering
    \footnotesize
    \setlength{\tabcolsep}{1.4pt}
    \begin{tabular}{@{}lrrrr@{}}
        \toprule
        Variant & PSNR$_{\mathrm{ROI}}\!\uparrow$ & SSIM$_{\mathrm{ROI}}\!\uparrow$
        & PSNR$\uparrow$ & SSIM$\uparrow$ \\
        \midrule
        \multicolumn{5}{@{}l}{\textit{Multimodal validation subset (CT/MRI/X-ray, 300 pairs, ep.\ 40)}} \\
        Plain             & 26.109 & 0.729 & 36.143 & 0.951 \\
        +C                & 26.736 & 0.741 & 35.727 & 0.945 \\
        +C+S              & 28.349 & 0.773 & 39.372 & 0.974 \\
        \textbf{CSG (+C+S+G)} & \textbf{30.253} & \textbf{0.827} & \textbf{40.014} & \textbf{0.977} \\
        \midrule
        \multicolumn{5}{@{}l}{\textit{Ultrasound validation controls (400 pairs, ep.\ 40)}} \\
        Without C (+S+G, 768-d) & 28.945 & 0.870 & 36.868 & \textbf{0.986} \\
        Token-scalar gate       & 29.164 & 0.874 & \textbf{37.457} & 0.985 \\
        \textbf{CSG (+C+S+G)}   & \textbf{29.310} & \textbf{0.875} & 36.910 & \textbf{0.986} \\
        \bottomrule
    \end{tabular}
    \caption{Additional component ablations using 40-epoch EMA checkpoints and
        direct decoder outputs. Top: progressive ablation across CT, MRI, and
        X-ray. Bottom: ultrasound controls removing latent compression
        (\emph{Without C}) or replacing the channel-wise gate with a jointly
        trained token-wise scalar gate (\emph{Token-scalar gate}), compared
        with CSG from Table~3 of the main paper.}
    \label{tab:mm_component_ablation}
\end{table}

\textbf{Removing compression and token-scalar gate control.} The bottom panel
of Table~\ref{tab:mm_component_ablation} compares two targeted ultrasound
controls under the exact 40-epoch protocol of Table~3 in the main paper:
removing latent compression (\emph{Without C}, operating directly on 768-d
tokens with \textbf{S+G}) trails full CSG by \(0.365\)\,dB in
\(\mathrm{PSNR}_{\mathrm{ROI}}\) at epoch~40, indicating faster convergence
with the compact 384-d latent space. Replacing the channel-wise gate with a
jointly trained token-wise scalar gate likewise degrades ROI restoration by
\(0.146\)\,dB, confirming the additional benefit of per-channel noise
allocation over uniform per-token scaling.

\textbf{Comparison with closed-form PCA compression.} To contextualize our
learned tied linear projector \(\mathbf{W} \in \mathbb{R}^{768 \times 384}\),
we fit uncentered SVD and centered PCA (\(768 \to 384\)) on the frozen MAE
encoder features of all 25,594 ultrasound training pairs and evaluate round-trip
feature MSE and fixed-decoder image reconstruction on the 400-pair ultrasound
validation set (Table~\ref{tab:pca_comparison}). While closed-form SVD/PCA
achieves slightly lower feature MSE, the fixed-decoder global reconstruction
PSNR differs by less than \(0.01\)\,dB (\(-0.0084\)\,dB on clean images and
\(-0.0091\)\,dB on marked images). Thus, the learned projection matches
closed-form PCA in reconstruction fidelity while decoupling the encoder and DDT
channel dimensions directly within the end-to-end training stage without
requiring a separate full-dataset SVD/PCA pass.

\begin{table}[!htb]
    \centering
    \footnotesize
    \setlength{\tabcolsep}{1.4pt}
    \begin{tabular}{@{}lccc@{}}
        \toprule
        Method (\(768\!\to\!384\)) & Val MSE & Clean & Marked \\
        \midrule
        Learned \(\mathbf{W}\) (ours) & \(2.84\!\times\!10^{-4}\) & 38.721 / 0.989 & 37.514 / 0.987 \\
        Uncentered SVD                & \(2.18\!\times\!10^{-4}\) & 38.713 / 0.989 & 37.505 / 0.987 \\
        Centered PCA                  & \(2.17\!\times\!10^{-4}\) & 38.713 / 0.989 & 37.505 / 0.987 \\
        Uncompressed (768-d)          & --                        & 38.704 / 0.989 & 37.496 / 0.987 \\
        \bottomrule
    \end{tabular}
    \caption{Closed-form linear compression diagnostic on the 400-pair
        ultrasound validation set using the frozen MAE encoder and fixed RAE
        decoder. \emph{Clean} and \emph{Marked} report global PSNR / SSIM. All
        projections are fitted solely on the training split.}
    \label{tab:pca_comparison}
\end{table}

\subsection{DDT Model-Scale Ablation}

The RAE paper~\citep{zheng2025rae} reports that DDT training becomes unstable
when the decoder branch's hidden width is set smaller than the dimensionality
of the encoder's output tokens, and recommends keeping the DDT decoder width at
or above this dimension.
Because CSG already compresses the encoder output from \(d=768\) to a compact
latent of \(d'=384\) before the DDT (as defined in the notation above), our default
DDT configuration operates on the \emph{compressed} \(d'=384\)-dimensional
tokens rather than the original \(d=768\)-dimensional encoder tokens.
This raises a natural question: does the RAE-reported instability apply
relative to the pre-compression encoder width \(d\), or relative to the
post-compression DDT input width \(d'\)?

To test this, we construct a small DDT variant, \emph{Ours-Small}, whose
DDT head width \(h_{\mathrm{DDT}}=512\) is set \emph{below} the encoder's raw
output dimension \(d=768\), while remaining \emph{above} our compact latent
dimension \(d'=384\).
This configuration lets us check whether the instability reported in RAE is
tied to \(d\) (in which case Ours-Small should degrade or fail to train) or to
\(d'\) (in which case Ours-Small should train normally, since its head
width of 512 already exceeds \(d'=384\)).
We compare against a base-size configuration, \emph{Ours-Base}
(\(h_{\mathrm{DDT}}=1024\)), and a larger configuration, \emph{Ours-Large}
(\(h_{\mathrm{DDT}}=2048\)), at comparable depth.
All three variants use the same sparse DDT training protocol as the main
configuration (as described in the sparse DDT training subsection above).
The configuration used in the main paper (referred to as a ``DiT-B variant''
in the main text) corresponds to \emph{Ours-Base} above, a DiT variant
adapted to the ViT-B pipeline, with hidden width \(h=196\).

\begin{table*}[!htb]
    \centering
    \normalsize
    \begin{tabular*}{\textwidth}{@{\extracolsep{\fill}}lrrrrrr@{}}
        \toprule
        Variant & \(h\) & \(L\) & Heads & \(h_{\mathrm{DDT}}\) & Params & GFLOPs/step \\
        \midrule
        Ours-Small       & 128 & 8  & 4 & 512  & 14.640M  & 1.112 \\
        Ours-Base        & 196 & 12 & 7 & 1024 & 53.530M  & 6.398 \\
        Ours-Large        & 384 & 12 & 6 & 2048 & 207.220M & 16.590 \\
        \bottomrule
    \end{tabular*}
    \caption{DDT model-scale ablation: architecture and per-step computational cost.
        \(h\) and \(L\) denote the DDT hidden size and depth, respectively;
        \(h_{\mathrm{DDT}}\) is the DDT head width. Ours-Small remains below
        the raw encoder output dimension \(d=768\) but above the compact latent
        dimension \(d'=384\).}
    \label{tab:ddt_small_decoder}

    \vspace{6pt}

    \begin{tabular*}{\textwidth}{@{\extracolsep{\fill}}lcrrrr@{}}
        \toprule
        Variant & Epoch & PSNR$_{\mathrm{ROI}}\!\uparrow$
        & SSIM$_{\mathrm{ROI}}\!\uparrow$
        & PSNR$\!\uparrow$ & SSIM$\!\uparrow$ \\
        \midrule
        Ours-Small & 40  & 27.950 & 0.855 & 36.610 & 0.986 \\
        Ours-Base  & 40  & 29.310 & 0.875 & 36.910 & 0.986 \\
        Ours-Large & 40  & 30.080 & 0.884 & 37.050 & 0.986 \\
        Ours-Small & 100 & 29.630 & 0.880 & 37.020 & 0.986 \\
        Ours-Base  & 100 & 30.582 & 0.890 & 37.146 & 0.987 \\
        Ours-Large & 100 & 31.236 & 0.897 & 37.204 & 0.987 \\
        \bottomrule
    \end{tabular*}
    \caption{Restoration quality for the small, base, and large DDT configurations
        on the annotation ROI and full image, reported at 40 and 100 training
        epochs.}
    \label{tab:ddt_small_decoder_quality}
\end{table*}

Tables~\ref{tab:ddt_small_decoder} and~\ref{tab:ddt_small_decoder_quality}
report the DDT architecture/cost and reconstruction quality, respectively.
The quality table reports the small, base, and large configurations after 40
and 100 training epochs. For efficiency, the results reported in the main paper
are based on our base configuration, Ours-Base. All three scale configurations
use the same encoder, pixel-space decoder, segmentation head, projector, and
Channel Gate. Increasing the DDT scale improves both ROI and global metrics,
indicating that the CSG framework has good scaling capacity: the same design can
accommodate progressively larger DDT configurations. The highest overall performance is achieved
after the 100-epoch schedule, and this extensibility is achieved without changing
the surrounding encoder, decoder, or auxiliary modules.

\subsection{Inference Denoising Steps and Context Ablation}

We study how the number of DDT sampling steps and the dilated context region
\(\mathcal{C}\) affect reconstruction quality at inference time, evaluated on
the full 400-pair ultrasound validation set using the main
evaluation checkpoint rather than the 40-epoch training snapshot used in the
schedule ablation below.

\textbf{Steps sweep.} Table~\ref{tab:steps_context} reports a sweep of the number of
denoising steps from 1 to 50 with the context region enabled (Context = Yes).
The reported metrics are nearly flat across this range: the best observed ROI
PSNR/SSIM values are obtained around 5--10 steps, while 1--2 steps remain
close to the best observed values and the metrics change only marginally beyond
10 steps. The default of 20 steps used for validation-time image metrics lies
within this range.

\textbf{Context ablation.} Removing the dilated context tokens (Context = No,
keeping only the target token set \(\mathcal{T}\) without \(\mathcal{C}\)) at
20 steps leads to a substantial drop in both full-image and ROI metrics,
with ROI metrics affected more severely than global metrics.

\begin{table}[ht]
    \centering
    \small
    \setlength{\tabcolsep}{1mm}
    \begin{tabular}{@{}cccccc@{}}
        \toprule
        Steps & Context                         & PSNR$_{\mathrm{ROI}}\!\uparrow$
              & SSIM$_{\mathrm{ROI}}\!\uparrow$
              & PSNR$\uparrow$                  & SSIM$\uparrow$                                           \\
        \midrule
        1     & Yes                             & 31.490                          & 0.890 & 44.720 & 0.994 \\
        2     & Yes                             & 31.680                          & 0.893 & 44.840 & 0.994 \\
        5     & Yes                             & 31.740                          & 0.894 & 44.800 & 0.994 \\
        10    & Yes                             & 31.740                          & 0.894 & 44.750 & 0.994 \\
        20    & Yes                             & 31.720                          & 0.893 & 44.680 & 0.994 \\
        50    & Yes                             & 31.600                          & 0.892 & 44.530 & 0.994 \\
        \midrule
        20    & No                              & 22.750                          & 0.596 & 39.960 & 0.991 \\
        \bottomrule
    \end{tabular}
    \caption{Inference denoising steps and context ablation on the 400-pair
        ultrasound validation set. \emph{Context}: whether dilated context tokens
        \(\mathcal{C}\) are included (Yes = full sparse set
        \(\mathcal{T}\cup\mathcal{C}\); No = target tokens \(\mathcal{T}\) only).}
    \label{tab:steps_context}
\end{table}

\textbf{Analysis.} \emph{Step count}: the denoiser is trained with a
training-time step count randomly sampled from \(\{1,2,3\}\) (see the Sparse
DDT Training subsection), and the ROI metrics are nearly flat from 1 to 50
steps, with the best values around 5--10 steps. In this validation sweep,
5--10 steps are a plausible compute-efficient alternative to the
20-step default, though the small differences do not establish a universal
optimum for every checkpoint or dataset.
\emph{Context}: removing the context tokens at 20 steps degrades
the ROI metrics much more than the full-image metrics, indicating that the
surrounding context is particularly important for local restoration.

\subsection{Hyperparameter Sensitivity Analysis}
\label{sec:hparam_sensitivity}

The inference-time selection thresholds and context dilation radius are set to
\((\theta_s, \theta_g, r) = (0.15, 0.8, 1)\) on the validation set. To assess
robustness across modalities, we perform single-factor sensitivity sweeps over
\(\theta_s \in \{0.10, 0.15, 0.20\}\), \(\theta_g \in \{0.70, 0.80, 0.90\}\),
and \(r \in \{1, 2, 3\}\) on the 400-pair ultrasound validation set and the full
1,328-image X-ray validation set, keeping the model checkpoint, denoising step
count (20 steps), and latent noise fixed across all settings. As summarized in
Table~\ref{tab:hparam_sensitivity}, varying \(\theta_s\) or \(\theta_g\) within
these ranges changes \(\mathrm{PSNR}_{\mathrm{ROI}}\) by at most 0.014\,dB on
ultrasound and 0.065\,dB on X-ray, while selected-token fractions remain nearly
unchanged. Increasing the inference context radius to \(r = 2\) or \(r = 3\)
nearly doubles to triples the sparse token count without improving restoration
quality: ultrasound \(\mathrm{PSNR}_{\mathrm{ROI}}\) drops by 0.146\,dB and
0.995\,dB (reflecting mismatch with the training context radius \(r_h = 1\)),
and X-ray shows no meaningful gain (\(+0.002\)\,dB at \(r = 2\), \(-0.024\)\,dB
at \(r = 3\)). Together with the gate lower-bound ablation in Table~6 of the
main paper (supporting \(g_{\min} = 0\)), these results indicate low sensitivity
around the default operating point \((0.15, 0.8, 1)\).

\begin{table}[!htb]
    \centering
    \footnotesize
    \setlength{\tabcolsep}{1.6pt}
    \begin{tabular}{@{}lrrrrr@{}}
        \toprule
        Setting & PSNR$_{\mathrm{ROI}}\!\uparrow$ & SSIM$_{\mathrm{ROI}}\!\uparrow$
        & PSNR$\uparrow$ & SSIM$\uparrow$ & Tok.\,(\%) \\
        \midrule
        \multicolumn{6}{@{}l}{\textit{Ultrasound validation set (400 pairs)}} \\
        Default                      & 31.719 & 0.893 & 44.681 & 0.994 & 3.34 \\
        \(\theta_s = 0.10\)          & 31.733 & 0.893 & 44.658 & 0.994 & 3.36 \\
        \(\theta_s = 0.20\)          & 31.715 & 0.893 & 44.686 & 0.994 & 3.33 \\
        \(\theta_g = 0.70\)          & 31.718 & 0.893 & 44.637 & 0.994 & 3.36 \\
        \(\theta_g = 0.90\)          & 31.706 & 0.893 & 44.777 & 0.994 & 3.33 \\
        \(r = 2\)                    & 31.573 & 0.888 & 44.373 & 0.993 & 5.65 \\
        \(r = 3\)                    & 30.724 & 0.866 & 43.751 & 0.993 & 8.23 \\
        \midrule
        \multicolumn{6}{@{}l}{\textit{X-ray validation set (1,328 pairs)}} \\
        Default                      & 33.846 & 0.860 & 41.200 & 0.969 & 2.70 \\
        \(\theta_s = 0.10\)          & 33.852 & 0.860 & 41.200 & 0.969 & 2.70 \\
        \(\theta_s = 0.20\)          & 33.845 & 0.860 & 41.201 & 0.969 & 2.69 \\
        \(\theta_g = 0.70\)          & 33.781 & 0.859 & 41.145 & 0.969 & 2.74 \\
        \(\theta_g = 0.90\)          & 33.853 & 0.860 & 41.204 & 0.969 & 2.69 \\
        \(r = 2\)                    & 33.848 & 0.861 & 41.197 & 0.969 & 4.50 \\
        \(r = 3\)                    & 33.822 & 0.861 & 41.196 & 0.969 & 6.50 \\
        \bottomrule
    \end{tabular}
    \caption{Single-factor sensitivity analysis of \((\theta_s, \theta_g, r)\)
        at 20 denoising steps. \emph{Tok.\,(\%)} is the mean percentage of
        selected spatial tokens \(|\mathcal{T}\cup\mathcal{C}|/N\) across the
        validation set. Each panel follows the default evaluation protocol of
        its corresponding modality (consistent with Table~\ref{tab:steps_context}
        for ultrasound and Table~2 of the main paper for X-ray).}
    \label{tab:hparam_sensitivity}
\end{table}

\subsection{Denoising Schedule and Noise Injection Mode}

We explore alternative noise injection strategies for the sparse DDT denoiser,
including nonlinear time-shift schedules and different noise fusion modes.

\textbf{Nonlinear time-shift schedule.} Following the RAE framework, we
evaluate a capacity-dependent time-shift transformation:
\begin{equation}
    \label{eq:time_shift}
    \tilde{t} = \frac{s t}{1 + (s-1)t}, \quad
    s = \sqrt{\max\left(\frac{d_{\text{eff}}}{d_0}, 1\right)},
\end{equation}
where \(d_{\text{eff}} = d' \cdot N\) is the effective compressed latent dimension
and \(d_0 = 4096\) is the reference capacity. The clamp makes \(s\geq 1\).
Consequently, when \(d_{\text{eff}}>d_0\), \(\tilde{t}>t\) for
\(0<t<1\), while both endpoints remain unchanged. In the shifted setting,
\(\tilde{t}\) is used as the noise scale and as the starting time of the
denoising trajectory; the no-shift setting uses the raw \(t\) schedule.

\textbf{Noise injection modes.} For the time-shifted schedule, we compare two
channel-gated noise injection strategies, where \(\mathbf{g}\) is the per-token
gate vector, \(\bar{\mathbf{z}}^{\ell,m}\) is the channel-normalized marked
latent, \(\boldsymbol{\epsilon} \sim \mathcal{N}(\mathbf{0}, \mathbf{I})\),
and \(\sigma=\tilde{t}\):
\begin{itemize}
    \item \textbf{Add}: \(\bar{\mathbf{z}}^{\mathrm{noisy}} = \bar{\mathbf{z}}^{\ell,m} + \sigma \mathbf{g} \odot \boldsymbol{\epsilon}\),
    \item \textbf{Replace}: \(\bar{\mathbf{z}}^{\mathrm{noisy}} = (1 - \sigma \mathbf{g}) \odot \bar{\mathbf{z}}^{\ell,m} + \sigma \mathbf{g} \odot \boldsymbol{\epsilon}\).
\end{itemize}
The \emph{add} mode injects noise additively on top of the marked latent,
while \emph{replace} interpolates between the marked latent and pure noise
according to the gate strength. The two factors in this ablation are the
injection mode (\emph{add} versus \emph{replace}) and the time-shift
(disabled versus enabled); the no-shift rows use the raw-time trajectory for
the corresponding injection mode.

Table~\ref{tab:noise_mode} summarizes the 40-epoch validation results for this
two-by-two comparison. Time-shift improves the ROI metrics under both
injection modes, so the benefit is not specific to either
\emph{replace} or \emph{add}. Both modes achieve identical
SSIM$_{\mathrm{ROI}}$ under the time-shifted schedule; for simplicity and
consistency with the additive formulation in Eq.~\ref{eq:noisy} of the main
paper, our main configuration uses time-shift with channel-gated additive
noise.

\begin{table}[ht]
    \centering
    \small
    \setlength{\tabcolsep}{3.5pt}
    \begin{tabular}{llcc}
        \toprule
        Mode    & Time-shift & PSNR$_{\mathrm{ROI}}\!\uparrow$ & SSIM$_{\mathrm{ROI}}\!\uparrow$ \\
        \midrule
        Replace & No         & 27.660                          & 0.845                           \\
        Replace & Yes        & 29.520                          & 0.876                           \\
        Add     & No         & 27.480                          & 0.842                           \\
        Add     & Yes        & 29.160                          & 0.876                           \\
        \bottomrule
    \end{tabular}
    \caption{Ablation of denoising schedule and noise injection mode. Evaluated on
        the 400-pair validation set after 40 epochs; values are reported from
        the EMA model output. The table is a $2\times2$ ablation over injection
        mode and time-shift.}
    \label{tab:noise_mode}
\end{table}

\subsection{Adaptive Noise Gating: Implementation of the \(g_{\min}\) Ablation}

We clarify how the gate lower-bound ablation (main paper, ``Adaptive noise
gating validation'') is implemented, since the clamp
\(\mathbf{g}_{\mathrm{eff}} = \max(\mathbf{g}, g_{\min})\) is applied
\emph{inside the gate forward pass when the noise-injected latent is
    constructed during sparse DDT training}, not as a post-hoc
intervention on a single fixed model at inference time. Concretely,
\(g_{\min}\) is exposed as a training-time hyperparameter (a channel-gate
noise floor) to the sparse DDT training script: it
sets a floor on the gate value used to construct the noise-injected latent
\(\bar{\mathbf{z}}^{\mathrm{noisy}}\) throughout training, so the DDT denoiser
learns to invert noise generated under that specific floor. Each row of the
ablation table therefore corresponds to a \emph{separately trained} sparse
DDT checkpoint --- with the encoder, projector, segmentation head, and
Channel Gate frozen and identical across all rows.
Each configuration is evaluated at its 40-epoch checkpoint, sweeping
\(g_{\min} \in \{0, 0.25, 0.5, 0.75, 1\}\) while holding all other Sparse DDT
Training settings in the subsection above fixed.

\subsection{Efficiency--Fidelity Trade-off}

Figure~\ref{fig:efficiency_tradeoff} visualizes this trade-off: CSG attains
the highest PSNR$_\mathrm{ROI}$ at a fraction of the inference time of the
diffusion-based baselines (SD1.5, SD2).

\subsection{REPA Intermediate-Layer Alignment Ablation}

\citet{yu2025repa} introduced Representation Alignment (REPA) to align
intermediate denoiser features with clean image representations from a
pretrained encoder. RAEv2~\citep{singh2026raev2} uses the clean RAE latent
as the alignment target. We ablate this mechanism to assess
its contribution to our ultrasound annotation removal task.

\textbf{Implementation.} Following RAEv2, we apply REPA at 1-indexed layer 8 of the DDT
encoder branch (the decoupled DDT used here comprises a 12-layer encoder stream
and a 2-layer decoder head; the alignment branch is taken from the encoder
stream) using a lightweight MLP projector: LayerNorm
\(\to\) Linear(196\(\to\)256) \(\to\) SiLU \(\to\) Linear(256\(\to\)384). The
projector maps the intermediate DDT encoder features (196-dim, matching the DDT
hidden size \(h\)) to the compact latent
space (384-dim) and is supervised by MSE loss against the ground-truth clean
projected latent on the selected annotation tokens. The REPA loss weight is set
to 0.5, and the projector is trained jointly with the DDT denoiser while all
other modules remain frozen.

\textbf{Results.} Table~\ref{tab:repa} reports validation metrics at the
40-epoch checkpoint. The changes remain small across both ROI and full-image
metrics, so this single-checkpoint comparison provides no clear evidence of a
practically meaningful REPA gain in this setting.

\begin{table}[ht]
    \centering
    \small
    \begin{tabular}{lcccc}
        \toprule
        Variant    & PSNR$_{\mathrm{ROI}}\!\uparrow$ & SSIM$_{\mathrm{ROI}}\!\uparrow$
                   & PSNR$\uparrow$                  & SSIM$\uparrow$                                    \\
        \midrule
        w/o REPA   & 29.308                          & 0.875                           & 36.907 & 0.986  \\
        w/ REPA    & 29.385                          & 0.875                           & 37.028 & 0.986  \\
        \midrule
        Difference & +0.077                          & 0.000                           & +0.121 & 0.000  \\
        \bottomrule
    \end{tabular}
    \caption{REPA intermediate-layer alignment ablation. Evaluated on the
        400-pair validation set at the 40-epoch DDT checkpoint. Differences
        are computed before rounding.}
    \label{tab:repa}
\end{table}

\begin{figure*}[!t]
    \centering
    \includegraphics[width=\linewidth]{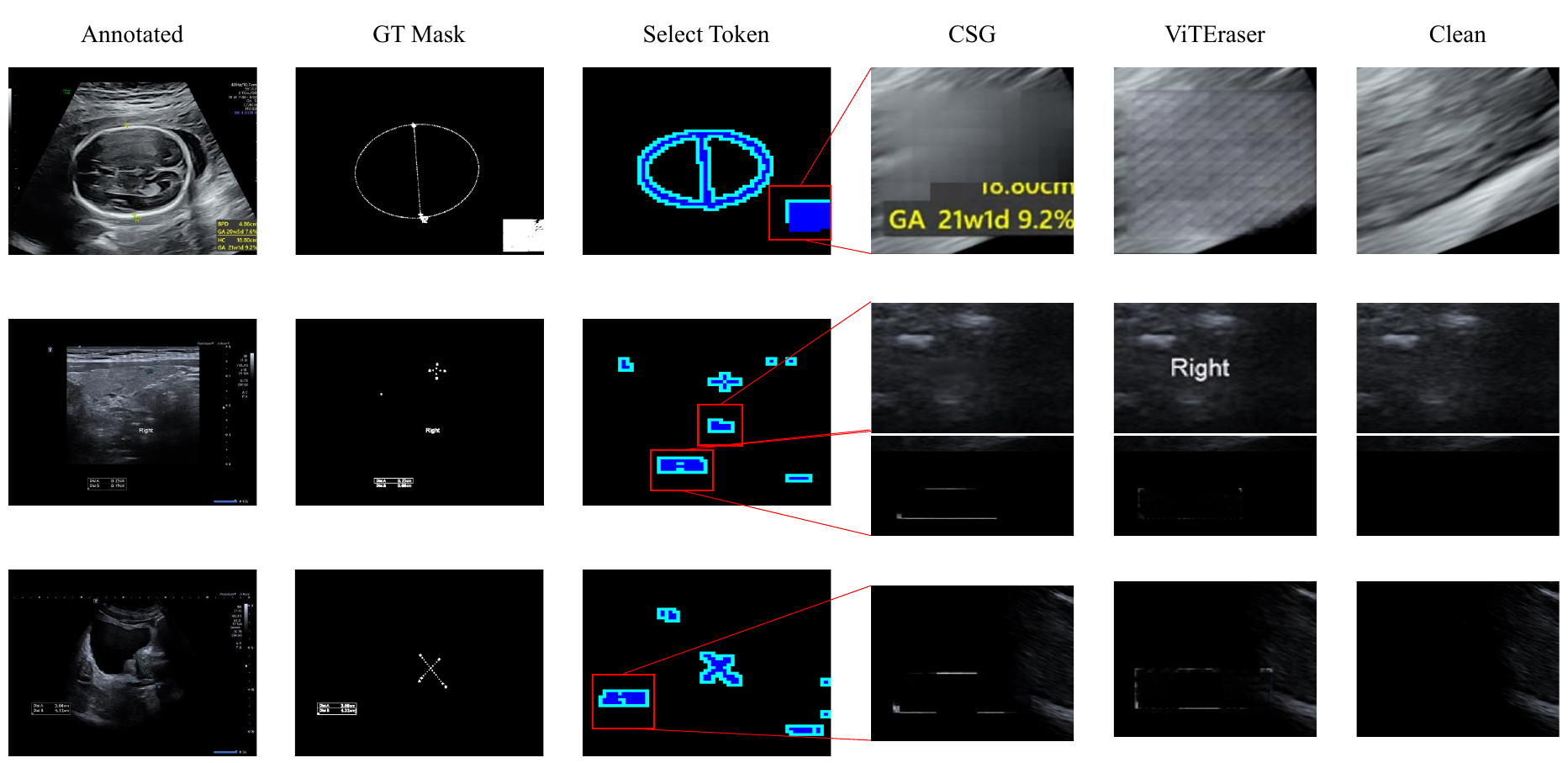}
    \caption{Qualitative analysis of worst-case predictions. Each row shows (from
        left to right): the annotated input image, the ground-truth annotation mask,
        CSG's selected tokens (dark blue: predicted mask, light blue: context),
        CSG's reconstruction, ViTEraser's reconstruction, and the clean reference.
        Despite segmentation gaps in challenging cases (e.g., dense text, thin boundaries),
        CSG produces more contextually plausible inpainting than the repetitive
        texture artifacts observed for ViTEraser in these selected cases.}
    \label{fig:worst_cases}
\end{figure*}

\subsection{Qualitative Analysis of Worst-Case Predictions}

To provide a qualitative analysis, we visualize three representative
examples selected from the 20 test images with the lowest CSG ROI PSNR on the
1,000-pair ultrasound test set, alongside predictions from the strongest
baseline, ViTEraser. Figure~\ref{fig:worst_cases} shows these challenging
cases, where both methods exhibit limitations. In the selected token visualization, dark blue indicates
the predicted annotation mask region, while light blue denotes the context region
used for reconstruction guidance.

\textbf{Case 1 (top row):} The input contains dense text annotations in the
lower-right corner. Our model exhibits partial under-selection in this region,
missing portions of the text mask. Despite this segmentation gap, the
reconstructed output still recovers reasonable color and texture in the covered
areas. In this selected example, ViTEraser exhibits repetitive texture artifacts
rather than inferring plausible content from surrounding context.

\textbf{Case 2 (middle row):} The text annotation is successfully removed by CSG,
while ViTEraser fails to eliminate the text completely. Both methods miss portions
of the distance measurement box edges below the main annotation region, indicating
that fine boundary structures remain challenging for both approaches.

\textbf{Case 3 (bottom row):} Similar to Case 2, the distance measurement box
boundaries are incompletely removed by both methods, highlighting a shared
limitation in detecting and reconstructing thin, low-contrast geometric structures.

These failure cases reveal that mask under-selection and fine-structure detection
remain open challenges. Nevertheless, in these examples CSG still produces more
plausible inpainting than ViTEraser's pattern repetition.

\end{document}